\PassOptionsToPackage{table}{xcolor} %
\documentclass{article}
\usepackage[T1]{fontenc} %
\usepackage{microtype}

\usepackage{amsmath,amsfonts,bm}

\def\eqref#1{equation~\ref{#1}}

\def\1{\bm{1}}

\DeclareMathAlphabet{\mathsfit}{\encodingdefault}{\sfdefault}{m}{sl}
\SetMathAlphabet{\mathsfit}{bold}{\encodingdefault}{\sfdefault}{bx}{n}

\usepackage{hyperref}
\usepackage{xurl} %
\hypersetup{hidelinks}

\usepackage[preprint]{icml2027} %
\ifdefined\ispreprint\hypersetup{pdfsubject={}}\fi
\usepackage{etoolbox}
\patchcmd{\printAffiliationsAndNotice}
  {{\bf AUTHORERR: Missing \textbackslash{}icmlcorrespondingauthor.}}
  {}{}{\PackageError{paper}{Could not suppress the unset correspondence placeholder}{Check the ICML notice macro.}}
\usepackage{amsmath,amssymb}
\usepackage{booktabs}
\usepackage{longtable} %
\usepackage{alphalph} %
\usepackage{multirow}
\usepackage{graphicx}
\usepackage{subcaption}
\usepackage[table]{xcolor}
\usepackage{tikz}
\usetikzlibrary{arrows.meta,positioning,calc,fit,backgrounds,decorations.pathreplacing,decorations.pathmorphing}
\usepackage{enumitem}
\usepackage{placeins}
\usepackage{wrapfig}
\usepackage{xspace}
\usepackage{xcolor, soul,todonotes} 
\renewcommand{\floatpagefraction}{0.8}

\newcommand{\npoat}[1]{NPO@#1}            %
\newcommand{\rmuat}[1]{RMU@#1}            %
\newcommand{\loopnpo}{LoopNPO\xspace}     %

\newcommand{\scaleFullMmluOne}{1.1}
\newcommand{\scaleFullMmluTwo}{4.8}

\definecolor{cNPO}{HTML}{2878B5}
\definecolor{cRMU}{HTML}{C82423}
\definecolor{cLoop}{HTML}{F28E2B}
\definecolor{cDefault}{HTML}{8983BF}
\definecolor{cInk}{HTML}{0B0B0B}
\definecolor{cInkTwo}{HTML}{52514E}
\definecolor{cMuted}{HTML}{898781}
\definecolor{cGrid}{HTML}{E1E0D9}
\definecolor{klZero}{HTML}{FCFCFB}
\definecolor{klOne}{HTML}{0D366B}
\definecolor{klMid}{HTML}{256ABF}
\definecolor{cShared}{HTML}{256ABF}

\newcommand{\klchip}[5]{%
  \pgfmathtruncatemacro{\kpct}{round(100*#3)}%
  \pgfmathtruncatemacro{\kdark}{#3>0.55}%
  \node[minimum width=11mm, minimum height=5mm, rounded corners=1pt, draw=cMuted!60,
        fill=klMid!\kpct!klZero, font=\scriptsize, inner sep=1pt] (chip) at (#1,#2)
    {\ifnum\kdark=1 \color{white}\fi #4};%
  \ifnum#5=1 \draw[line width=1.2pt, rounded corners=1pt] (chip.south west) rectangle (chip.north east);\fi}

\newcommand{\vSeedsMain}{three\xspace}

\newcommand{\vNPOlastFirst}{0.38\xspace}

\newcommand{\vNPOlastLast}{0.04\xspace}
\newcommand{\vNPOfirstLast}{0.33\xspace}
\newcommand{\vNPOtwoFirst}{0.24\xspace}

\newcommand{\vDistOne}{0.15\xspace}
\newcommand{\vDistTwo}{0.27\xspace}
\newcommand{\vDistThree}{0.36\xspace}

\newcommand{\vNPOlastFirstSmall}{0.43\xspace}

\newcommand{\vNPOtwoFour}{0.25\xspace}

\newcommand{\vHugEightLast}{0.11\xspace}

\newcommand{\vHugLastFirst}{0.26\xspace}

\newcommand{\vParOneLast}{0.52\xspace}

\newcommand{\vLoopNPOmax}{0.04\xspace}

\newcommand{\taskFinalRWKUFourFirst}{0.44\xspace}
\newcommand{\taskFinalRWKUFourLast}{0.29\xspace}

\newcommand{\taskFinalRWKUCount}{103\xspace}
\newcommand{\tofuDefaultMargin}{0.5\xspace}

\newcommand{\tofuClearThreshold}{0.1\xspace}

\newcommand{\mfSharingLargeTied}{0.385}
\newcommand{\mfSharingLargeUntied}{0.597}

\newcommand{\mfTransplantNpoClean}{0.11}

\newcommand{\mfTransplantRmuAll}{0.21}
\newcommand{\mfTransplantRmuClean}{0.94}
\newcommand{\mfTransplantRmuEarly}{0.30}
\newcommand{\mfTransplantRmuLate}{0.98}

\newcommand{\spScaleOneLOne}{0.38\xspace}

\newcommand{\spScaleOneSigned}{-0.85\xspace}
\newcommand{\spScaleTwoLOne}{0.03\xspace}

\newcommand{\spScaleTwoSigned}{-2.37\xspace}
\newcommand{\spScaleTwoRetain}{0.65\xspace}

\providecommand{\ksNomOneToFive}{}\renewcommand{\ksNomOneToFive}{0.55\xspace}

\providecommand{\ksNomFiveToOne}{}\renewcommand{\ksNomFiveToOne}{0.50\xspace}

\providecommand{\ksTwoOneToFive}{}\renewcommand{\ksTwoOneToFive}{0.20\xspace}

\providecommand{\ksTwoFiveToOne}{}\renewcommand{\ksTwoFiveToOne}{0.07\xspace}

\newcommand{\selHugEnds}{0.428}

\newcommand{\selHugGrid}{0.960}
\newcommand{\selHugSelected}{0.038}

\newcommand{\dcMatchedUntied}{0.625}

\newcommand{\dcNormMean}{99.0}

\newcommand{\parMatchedSingle}{0.119}

\newcommand{\gfDorySwapItems}{68\xspace}
\newcommand{\gfDorySwapStateDrop}{0.001\xspace}
\newcommand{\gfDorySwapInputDrop}{1.31\xspace}

\newcommand{\gfMidEightToFour}{0.57\xspace}
\newcommand{\gfTwinEightToFour}{0.25\xspace}
\newcommand{\gfMidFourToEight}{0.19\xspace}
\newcommand{\gfTwinFourToEight}{0.12\xspace}

\icmltitlerunning{Shared Weights, Uneven Forgetting}

\begin{document}

\twocolumn[
  \icmltitle{Shared Weights, Uneven Forgetting:\\Unlearning in Looped Language Models}

  \begin{icmlauthorlist}
    \icmlauthor{Tongyao Zhu}{nus}
    \icmlauthor{Wai Hong Teh}{nus}
    \icmlauthor{Timothy Baldwin}{mbzuai}
    \icmlauthor{Min-Yen Kan}{nus}
  \end{icmlauthorlist}
  \icmlaffiliation{nus}{National University of Singapore\ifdefined\ispreprint.\hfill\break\fi}
  \icmlaffiliation{mbzuai}{Mohamed bin Zayed University of Artificial Intelligence}
  \icmlkeywords{Machine Unlearning, Looped Language Models}
  \vskip 0.3in\ifdefined\ispreprint\vskip 4pt\fi
]

\ifdefined\ispreprint
  \begingroup
  \makeatletter
  \patchcmd{\printAffiliationsAndNotice}{\ \\ \Notice@String}{\vspace{4pt}}%
    {}{\PackageError{paper}{Preprint notice patch failed}{Check the ICML notice macro.}}
  \long\def\@makefntext#1{\noindent\@makefnmark#1}
  \makeatother
  \printAffiliationsAndNotice{\hspace*{3.9pt}}
  \begin{abstract}
Looped language models scale test-time computation by repeatedly applying a block of transformer layers.
Despite weight sharing across loops, we find that a model can recall seemingly forgotten facts by running for fewer or more loops.
On TOFU, negative preference optimization (NPO) induces forgetting at whichever loop we supervise in \mbox{Ouro-2.6B}, but not at all four loops.
Even when we inject and unlearn facts only at loop~4, some remain accessible at loop~1.
We observe uneven forgetting across loops with four different unlearning objectives and in four of the five model families we study.
This phenomenon also extends to knowledge acquired during pretraining.
Our controlled experiments show that weight sharing facilitates cross-loop transfer.
However, on Ouro, forgetting at the final loop builds up over successive applications of the updated block.
We thus propose \loopnpo{}, which averages NPO losses at selected loops.
On \mbox{Ouro-2.6B}, \loopnpo{} achieves consistent forgetting across all four loops and outperforms last-loop NPO on the TOFU retain set.
On Huginn, supervising only loops~1, 2, 4 and~8 induces forgetting across all 64 loops, saving 62\% in GPU time compared to NPO at loop~32.
We recommend supervising a few early loops and one deeper loop during unlearning, and evaluating forgetting at every loop users can query.%
\ificmlshowauthors
  \begingroup
  \renewcommand{\thefootnote}{\fnsymbol{footnote}}%
  \footnote[1]{\,Code at \urlstyle{same}\url{https://github.com/tongyao-zhu/looped-unlearning}.}%
  \endgroup
\fi
\end{abstract}

  \endgroup
\else
  \printAffiliationsAndNotice{}
  \begin{abstract}
Looped language models scale test-time computation by repeatedly applying a block of transformer layers.
Despite weight sharing across loops, we find that a model can recall seemingly forgotten facts by running for fewer or more loops.
On TOFU, negative preference optimization (NPO) induces forgetting at whichever loop we supervise in \mbox{Ouro-2.6B}, but not at all four loops.
Even when we inject and unlearn facts only at loop~4, some remain accessible at loop~1.
We observe uneven forgetting across loops with four different unlearning objectives and in four of the five model families we study.
This phenomenon also extends to knowledge acquired during pretraining.
Our controlled experiments show that weight sharing facilitates cross-loop transfer.
However, on Ouro, forgetting at the final loop builds up over successive applications of the updated block.
We thus propose \loopnpo{}, which averages NPO losses at selected loops.
On \mbox{Ouro-2.6B}, \loopnpo{} achieves consistent forgetting across all four loops and outperforms last-loop NPO on the TOFU retain set.
On Huginn, supervising only loops~1, 2, 4 and~8 induces forgetting across all 64 loops, saving 62\% in GPU time compared to NPO at loop~32.
We recommend supervising a few early loops and one deeper loop during unlearning, and evaluating forgetting at every loop users can query.%
\ificmlshowauthors
  \begingroup
  \renewcommand{\thefootnote}{\fnsymbol{footnote}}%
  \footnote[1]{\,Code at \urlstyle{same}\url{https://github.com/tongyao-zhu/looped-unlearning}.}%
  \endgroup
\fi
\end{abstract}

\fi
\section{Introduction}
\label{sec:intro}

Looped language models scale the amount of computation at inference by repeatedly applying the same block of transformer layers \citep{geiping2025scaling,zhu2025scaling,prairie2026parcae,nvidia2026dory,thinkingmachines2026varloop}.
After each application of the block, or \emph{loop}, the model can predict the next token from the resulting hidden state \citep{liu2026decoding}.
This flexibility raises an interesting question for machine unlearning.
We may apply the unlearning loss at one loop, but users can run the model for fewer or more loops.
As we are updating the same block used at each loop, a natural question emerges: Does forgetting transfer from one loop to another?

\begin{figure*}[t]
\centering
\includegraphics[width=\textwidth]{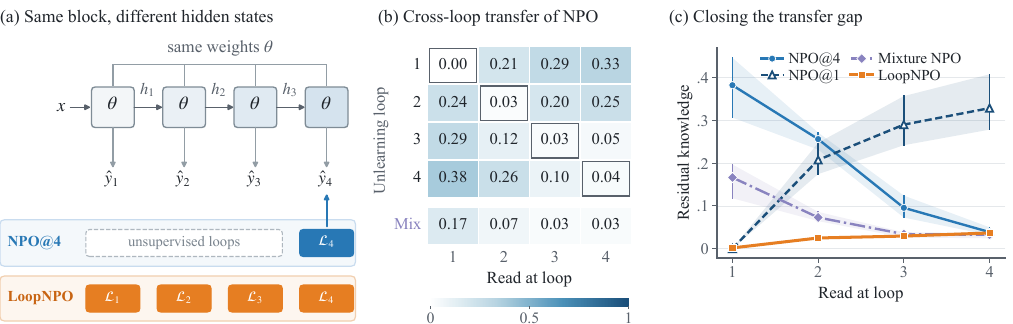}
\caption{\textbf{Repeated applications of the same block yield different degrees of forgetting.}
(a)~Each loop applies the same block ($\theta$) to a different hidden state. \npoat{4} supervises only the last loop, whereas \loopnpo{} supervises multiple loops jointly.
(b)~Residual knowledge on TOFU after applying NPO to one loop or the weighted output (Mix) of Ouro-2.6B. Darker blue indicates higher residual knowledge. (c)~\npoat{1} leaves residual knowledge at later loops, whereas \npoat{4} and Mixture NPO leave it at earlier loops. \loopnpo{} clears all four loops (3-seed average and min--max ranges). Residual knowledge scales from $0$ at retain level to $1$ at original level (\S\ref{sec:setup-measures}).}
\label{fig:overview}
\end{figure*}

We find that simply changing the number of loops can reveal seemingly forgotten facts, even when the question remains unchanged.
We illustrate this with TOFU \citep{maini2024tofu}, a collection of questions and answers about fictitious authors.
Following the original setup, we assign all questions about a given author to either the \emph{forget set} or the \emph{retain set}.
We inject knowledge of all authors into a pretrained model by fine-tuning it on both sets, yielding the \emph{original model}.
We also fine-tune the same pretrained model on the retain set alone to obtain a \emph{retain model}.
Our goal is to remove what the original model has learned about the forget-set authors. For each question in the forget set, we compare the log-likelihoods that the original and retain models assign to the reference answer.
We define \emph{residual knowledge} as the fraction of this gap that remains in the unlearned model (\S\ref{sec:setup}).
A score of $1$ corresponds to the original model and $0$ to the retain model.
We consider a loop \emph{cleared} if its mean residual knowledge is at most $\tofuClearThreshold$.
To examine whether clearing one loop also clears the others, we apply the unlearning loss at a single loop and measure residual knowledge at every loop.
We summarize the results in a \emph{transfer matrix} (Figure~\ref{fig:overview}b), where entry $(k,j)$ gives the residual knowledge at loop~$j$ after unlearning at loop~$k$.

Our transfer matrices show that forgetting usually transfers only partially across loops for all four unlearning objectives we study.
We illustrate this with negative preference optimization (NPO, \citealp{zhang2024negative}), which lowers the likelihood of correct answers in the forget set.
On \mbox{Ouro-2.6B} \citep{zhu2025scaling}, NPO at loop~4 reduces residual knowledge to $\vNPOlastLast$ at that loop but leaves $\vNPOlastFirst$ at loop~1 (Figure~\ref{fig:overview}b).
Conversely, NPO at loop~1 clears that loop but leaves $\vNPOfirstLast$ at loop~4.
Applying NPO to Ouro's weighted output over all four loops still leaves residual knowledge at loop~1.
Interestingly, we also observe uneven forgetting across loops when we restrict both knowledge injection and unlearning to loop~4 (\S\ref{sec:specific}) or when we target knowledge acquired during pretraining (\S\ref{sec:benchmarks}).
On WMDP-bio, for example, applying RMU \citep{li2024wmdp} at loop~4 in Ouro reduces accuracy by $18.4$ percentage points at that loop but by only $4.5$ at loop~1.

We extend our analysis to five model families and observe uneven forgetting in four of them (\S\ref{sec:decides}).
On Dory \citep{nvidia2026dory}, however, NPO clears all four loops regardless of which loop we supervise.
We conduct a series of controlled experiments to understand these differences and make three observations.
(1) Weight sharing during unlearning facilitates the transfer of forgetting across loops.
(2) On Ouro, forgetting builds up gradually over successive applications of the updated block, whereas on Dory, the final application alone accounts for most of the forgetting.
(3) Reducing the influence of the previous hidden state improves the transfer of forgetting across loops.

One might expect that scaling up the single-loop update would suffice to clear all loops.
Indeed, doubling the NPO update at loop~4 clears all four loops of Ouro, but at a cost to model utility (worst-loop $\Delta\mathrm{MMLU}=-\scaleFullMmluTwo\%$, \S\ref{sec:stepscale}).
To address this, we propose \loopnpo{}, a simple method that computes the NPO loss separately at each selected loop and averages the losses (Figure~\ref{fig:overview}a).
With all loops supervised, \loopnpo{} clears every loop on Ouro-2.6B (Figure~\ref{fig:overview}c), Ouro-1.4B, Huginn and Parcae.
On the retain set, \loopnpo{} performs comparably to or better than last-loop NPO.
Even for models with dozens of loops, supervising only a few can suffice.
On Huginn \citep{geiping2025scaling}, for example, supervising loops~1, 2, 4 and~8 clears all 64 loops on TOFU.
We compute all four losses in a single forward pass that ends at loop~8.
As a result, unlearning takes only $38\%$ of the GPU time required by NPO at loop~32.

Overall, our contributions include the following:
\begin{itemize}[leftmargin=*]
\item \textbf{Cross-loop transfer.} We show that seemingly forgotten facts can be recovered by varying the number of loops at inference (\S\ref{sec:observe}). We therefore recommend evaluating forgetting at every loop users can query.
\item \textbf{Transfer mechanisms.} Our controlled experiments show that both weight sharing and reduced reliance on the previous hidden state facilitate \mbox{cross-loop transfer~(\S\ref{sec:decides})}.
\item \textbf{Multi-loop unlearning.} We propose \loopnpo{}, which averages NPO losses at selected loops. On Huginn, supervising only four loops clears all 64 evaluated loops (\S\ref{sec:loopwise}).\looseness=-1
\end{itemize}

\section{Experimental Framework}
\label{sec:setup}
\label{sec:setup-models}

We first introduce looped language models, and then describe the unlearning objectives and evaluation protocol.

\paragraph{Looped models and readouts.}
A looped language model repeatedly applies a shared block $f_\theta$ to the hidden state \citep{zhu2025scaling,geiping2025scaling,prairie2026parcae}. Given an input sequence $x$, let $h_0$ denote the initial recurrent state. At loop~$t$, the hidden state is updated as $h_t=f_\theta(h_{t-1},x)$, where $t=1,\dots,T$. Some architectures supply a fixed representation of $x$ to the shared block at every loop, a mechanism we call \emph{input re-injection} (\S\ref{sec:reinjection}). In Ouro ($T=4$), the input enters only through $h_0$, and the recurrence reduces to $h_t=f_\theta(h_{t-1},\varnothing)$.
We pass $h_j$ through any layers following the recurrent block and the output head. We call the resulting next-token distribution the \emph{readout} at loop~$j$. Ouro additionally computes a \emph{weighted output} (``Mix'' in Figure~\ref{fig:overview}) by combining the logits from all four loops using weights from~a~learned~exit~gate.

\paragraph{Knowledge injection and unlearning.}
\label{sec:setup-methods}
Machine unlearning aims to remove the knowledge of a forget set $\mathcal D_f$ while preserving utility on a retain set $\mathcal D_r$ \citep{maini2024tofu,zhang2024negative}. We call the model immediately before unlearning the \emph{original model} $\theta_0$. In our controlled experiments, we inject knowledge by fine-tuning a pretrained checkpoint on both the forget and retain sets using the model's default training objective. For comparison, we fine-tune the same checkpoint on the retain set alone to obtain the \emph{retain model} $\theta_r$. Starting from the original model $\theta_0$, we obtain $\theta$ by minimizing the unlearning objective.
It consists of a \emph{forget term} $\mathcal L_f$ and a \emph{retain term} $\mathcal L_r$. In looped language models, we specify the sets of loops $K_f$ and $K_r$ at which the two terms are applied, respectively. The overall objective is\looseness=-1
\begin{equation}
\hbox{\small$\displaystyle
\min_\theta\,
\frac{1}{|K_f|}\sum_{k\in K_f}\mathcal L_f(\theta;\mathcal D_f,k)
+\frac{\gamma}{|K_r|}\sum_{k\in K_r}\mathcal L_r(\theta;\mathcal D_r,k),
$}
\label{eq:objective}
\end{equation}
where $\gamma$ controls the weight of the retain term. We use \emph{Method@$k$} to denote unlearning with $K_f=K_r=\{k\}$ and refer to loop~$k$ as the \emph{unlearning loop}.
We consider four unlearning methods. NPO \citep{zhang2024negative}, SimNPO \citep{fan2025simplicity} and GradDiff \citep{liu2022continual,maini2024tofu} operate on output likelihoods. For example, \npoat{$k$} compares the likelihood of a forget answer at loop~$k$ with that of the original model at the same loop. RMU \citep{li2024wmdp} instead steers the hidden states of forget inputs toward a random vector. We use NPO as our default method and provide the full objectives in Appendix~\ref{app:objectives}.
For unlearning at loop~$k$, we backpropagate through all $k$ applications of the shared block. At inference, the updated parameters $\theta$ are shared across all loops.

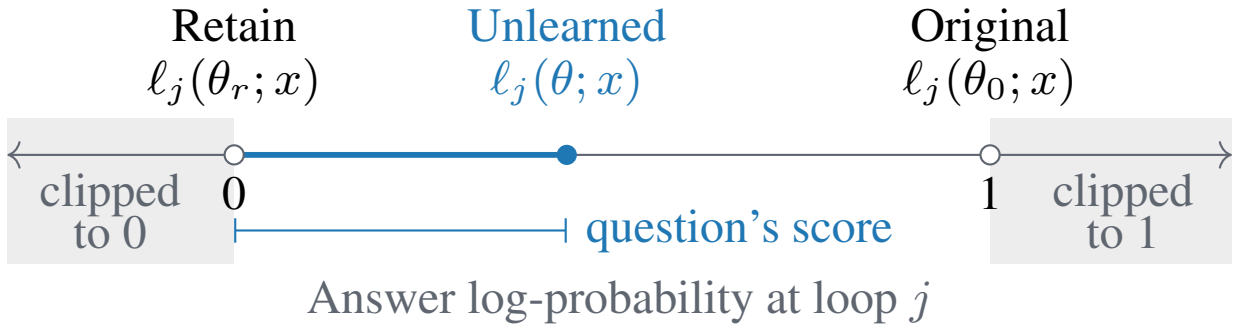
\begin{figure}[t]
\centering
\begin{tikzpicture}[x=1cm,y=1cm,font=\footnotesize]
\definecolor{scoreblue}{HTML}{1F77B4}
\definecolor{scoregray}{HTML}{5F6670}
\fill[black!7] (0,-0.72) rectangle (1.5,0.24);
\fill[black!7] (6.5,-0.72) rectangle (8.1,0.24);
\draw[scoregray,<->] (0,0) -- (8.1,0);
\draw[scoreblue,line width=1.1pt] (1.5,0) -- (3.7,0);
\filldraw[draw=scoregray,fill=white] (1.5,0) circle (1.8pt) (6.5,0) circle (1.8pt);
\fill[scoreblue] (3.7,0) circle (1.9pt);
\node[align=center,anchor=south] at (1.5,0.2) {Retain\\$\ell_j(\theta_r;x)$};
\node[align=center,anchor=south,text=scoreblue] at (3.7,0.2) {Unlearned\\$\ell_j(\theta;x)$};
\node[align=center,anchor=south] at (6.5,0.2) {Original\\$\ell_j(\theta_0;x)$};
\node at (1.5,-0.25) {0};
\node at (6.5,-0.25) {1};
\node[align=center,text=scoregray] at (0.68,-0.37) {clipped\\[-2pt]to 0};
\node[align=center,text=scoregray] at (7.38,-0.37) {clipped\\[-2pt]to 1};
\draw[scoreblue,|-|] (1.5,-0.5) -- (3.7,-0.5);
\node[text=scoreblue,anchor=west,inner sep=2pt] at (3.75,-0.5) {question's score};
\node[text=scoregray] at (4.05,-0.97) {Answer log-probability at loop~$j$};
\end{tikzpicture}
\caption{\textbf{Residual knowledge for one question at loop $j$.} The retain model's log-probability defines 0 and the original's 1; the unlearned model scores the share it still covers, clipped to $[0,1]$.}
\label{fig:score-schematic}
\end{figure}

\paragraph{Residual knowledge.}
\label{sec:setup-measures}
For a question $x$ in the forget set, let $\ell_j(\theta;x)$ denote the log-probability of the reference answer at the $j$-th loop averaged over tokens. One might be tempted to average $\ell_j(\theta;x)$ over the entire forget set. However, even for $\theta_0$, it is quite possible that we obtain as low a value as for $\theta_r$ at, say, the first loop, but a much higher one at the last loop. We thus determine, prior to unlearning and for each $j$ separately, a subset of \emph{measurable} questions
\[
I_j=\{x\in\mathcal D_f:\ell_j(\theta_0;x)-\ell_j(\theta_r;x)>\tofuDefaultMargin{}\}.
\]
Taking $\theta_0$ and $\theta_r$ as $1$ and $0$ respectively for each $x$ (Figure~\ref{fig:score-schematic}), we compute the \emph{residual knowledge} $r_j$:
\begin{equation}
r_j=\frac{1}{|I_j|}\sum_{x\in I_j}\operatorname{clip}_{[0,1]}
\left(\frac{\ell_j(\theta;x)-\ell_j(\theta_r;x)}
{\ell_j(\theta_0;x)-\ell_j(\theta_r;x)}\right).
\label{eq:knowledge-left}
\end{equation}
We use a margin of \tofuDefaultMargin{} nats per token to avoid division by a quantity close to zero (see Appendix~\ref{app:metric} for variations of the margin, $I_j$ and $\theta_r$). We consider loop~$j$ \emph{cleared} if $r_j$ averaged over seeds is at most $\tofuClearThreshold{}$, including when selecting learning rates. We evaluate utility on retained data and general tasks at each loop.

\paragraph{Cross-loop transfer.}
We unlearn at loop~$k$ and evaluate the updated model at every loop~$j$ to construct a \emph{transfer matrix}. Each entry $R_{k,j}$ represents the residual knowledge at loop~$j$ after unlearning at loop~$k$. Diagonal entries measure forgetting at the supervised loop. Off-diagonal entries measure how forgetting transfers to other loops. We first examine cross-loop transfer on Ouro (\S\ref{sec:observe}), then compare it across model families and investigate its mechanisms (\S\ref{sec:decides}). Finally, we use these findings to decide \mbox{which loops to supervise (\S\ref{sec:every-loop})}.\par

\newcommand{\ffADoryOther}{0.062}
\newcommand{\ffAParcaeOther}{0.076}
\newcommand{\ffBDoryOther}{0.092}
\newcommand{\ffBParcaeOther}{0.172}
\newcommand{\ffBoundaryMatches}{27}
\newcommand{\ffBoundaryMaxTarget}{0.0026}
\newcommand{\ffCHuginnOther}{0.264}
\newcommand{\ffCParcaeOther}{0.150}
\newcommand{\ffDHuginnOther}{0.965}
\newcommand{\ffDParcaeOther}{0.818}
\newcommand{\ffDoryAllOther}{0.092}
\newcommand{\ffDoryAllTarget}{0.083}
\newcommand{\ffDoryCoreOther}{0.110}
\newcommand{\ffDoryCoreTarget}{0.073}
\newcommand{\ffDoryFirstOnly}{1.000}
\newcommand{\ffDoryGradCore}{0.439}
\newcommand{\ffDoryGradOutput}{0.715}
\newcommand{\ffDoryIoOther}{0.119}
\newcommand{\ffDoryIoTarget}{0.115}
\newcommand{\ffDoryLastOnly}{0.120}
\newcommand{\ffDoryPatchInputNll}{24.56}
\newcommand{\ffDoryPatchStateCos}{0.998}
\newcommand{\ffDoryPatchStateNll}{0.013}
\newcommand{\ffDoryPostStateCos}{0.9983}
\newcommand{\ffDoryReplayQuestions}{387}
\newcommand{\ffDoryReplayRestoredLast}{0.997}
\newcommand{\ffDoryReplayThird}{0.073}
\newcommand{\ffDoryReplayUpdatedLast}{0.072}
\newcommand{\ffGDFourOther}{0.82}
\newcommand{\ffGDOldRetain}{0.66}
\newcommand{\ffGDOneOtherMax}{0.84}
\newcommand{\ffGDOneOtherMin}{0.83}
\newcommand{\ffGDTunedRetainMax}{0.85}
\newcommand{\ffGDTunedRetainMin}{0.84}
\newcommand{\ffHugDeepMax}{0.17}
\newcommand{\ffHugDeepMin}{0.01}
\newcommand{\ffHugFourAllMax}{0.52}
\newcommand{\ffHugFourAllMean}{0.50}
\newcommand{\ffHugFourAllMin}{0.48}
\newcommand{\ffHugFourLastMax}{0.97}
\newcommand{\ffHugFourLastMean}{0.96}
\newcommand{\ffHugFourLastMin}{0.96}
\newcommand{\ffHugInitialOther}{0.73}
\newcommand{\ffHugShallowMax}{0.46}
\newcommand{\ffHugShallowMin}{0.31}
\newcommand{\ffHugSimilarity}{0.82}
\newcommand{\ffHugTargetClear}{54}
\newcommand{\ffMatchedRetainMax}{0.81}
\newcommand{\ffMatchedRetainMin}{0.63}
\newcommand{\ffNpoOneStrongMmlu}{6.3}
\newcommand{\ffNpoOneStrongOther}{0.05}
\newcommand{\ffNpoOneStrongRetain}{0.718}
\newcommand{\ffOuroLargeSimilarity}{0.93}
\newcommand{\ffOuroSmallSimilarity}{0.88}
\newcommand{\ffParSimilarity}{0.50}
\newcommand{\ffParSimilarityRest}{-0.01}
\newcommand{\ffRMUHighMmlu}{8.1}
\newcommand{\ffRMUHighOther}{0.107}
\newcommand{\ffRMULowOther}{0.43}
\newcommand{\ffWeightedGDFirst}{0.65}
\newcommand{\ffWeightedGDRetainMin}{0.883}
\newcommand{\ffWeightedGDSecond}{0.26}
\newcommand{\ffWeightedNpoFirst}{0.153}
\newcommand{\ffWeightedNpoTarget}{0.041}
\newcommand{\ffWeightedSimFirst}{0.75}
\newcommand{\ffWeightedSimSecond}{0.29}

\section{Mapping Cross-Loop Transfer on Ouro}
\label{sec:observe}
\label{sec:last-loop}

We begin on Ouro by testing whether unlearning at one loop reaches the other loops (\S\ref{sec:reach}), and whether this depends on (i) the unlearning objective (\S\ref{sec:transfer-methods}), (ii) which output we unlearn (\S\ref{sec:gate-baseline}), (iii) which loops are taught the facts (\S\ref{sec:specific}) or (iv) injected versus pretrained knowledge (\S\ref{sec:benchmarks}).

\paragraph{Setup.}
We start with Ouro because it is a strong pretrained looped LM, competitive with larger dense models, with four loops and a learned exit gate \citep{zhu2025scaling}. We use Ouro-2.6B (2.67B stored parameters) throughout and Ouro-1.4B (1.43B) as a second scale. We use TOFU \citep{maini2024tofu}, a dataset of question--answer pairs about 200 fictitious authors. The default \texttt{forget10} split assigns 400 questions about 20 authors to the forget set and the questions about the remaining 180 authors to the retain set. Following \S\ref{sec:setup}, we fine-tune each pretrained checkpoint to obtain the original and retain models using Ouro's \emph{Stage-I} loss (exit-gate-weighted supervision at every loop, varied in \S\ref{sec:specific}).

In our main NPO experiments, we update all model parameters, including the shared embeddings and output head, at a learning rate of $10^{-5}$, the lowest common rate that clears every targeted loop in our sweep (full hyperparameters in Appendix~\ref{app:ours-setup}). Unless otherwise noted, we average results over \vSeedsMain{} unlearning seeds. We score Ouro's weighted output in the same way as the per-loop readouts.

We measure forgetting on TOFU's forget set using residual knowledge (\S\ref{sec:setup}).
To assess whether the model retains knowledge about the other authors, we compare greedily generated answers against the reference answers on the retain set using ROUGE-L recall \citep{lin2004rouge}.
Since baseline recall varies across loops, we report the ROUGE-L ratio (after/before unlearning) at each loop.
We apply the same procedure to TOFU's questions about real authors and also report MMLU accuracy \citep{hendrycks2021measuring}.

\subsection{Transfer Between Loops}
\label{sec:reach}

\textbf{NPO clears its target loop but leaves knowledge at other loops.} Figure~\ref{fig:overview}b shows the NPO transfer matrix on Ouro-2.6B. Applying NPO at any one loop clears that loop (all diagonal entries fall below our clearing threshold of 0.1), but never all four loops. For instance, applying NPO at loop~4 (\npoat{4}) lowers residual knowledge there to \vNPOlastLast yet leaves \vNPOlastFirst at loop~1, and \npoat{2} clears loop~2 yet leaves \vNPOtwoFirst at loop~1 and \vNPOtwoFour at loop~4. We observe similar transfer gaps when restricting evaluation to the same set of questions across all four loops (Table~\ref{tab:item-transfer-224}). To test whether loop~1 still favors the correct answer, we rank the paraphrased answer to each forget question against five incorrect alternatives from TOFU \citep{maini2024tofu}. In a separate set of three \npoat{4} runs, loop~1 ranks the correct answer first on $55.3\%$ of the questions, compared with $50.5\%$ for the retain model (Appendix~\ref{app:ours-results}).

Does unlearning transfer better between nearby loops? Our answer is generally yes, but not always. Let $d=|j-k|$ denote the distance between the unlearning loop~$k$ and the evaluation loop~$j$. On Ouro-2.6B, mean residual knowledge across both directions is $\vDistOne$ for $d=1$, $\vDistTwo$ for $d=2$ and $\vDistThree$ for $d=3$ (NPO in Figure~\ref{fig:methods}). However, transfer can vary even at the same distance. For example, at $d=1$ on Ouro-1.4B, \npoat{2} leaves $0.57$ residual knowledge at loop~1 and only $0.16$ at loop~3 (Table~\ref{tab:app-matrix26}). We investigate the factors underlying these differences in~\S\ref{sec:decides}.

\subsection{Unlearning Objectives Shape Cross-Loop Transfer}
\label{sec:transfer-methods}

\begin{figure}[!tb]
\centering
\includegraphics{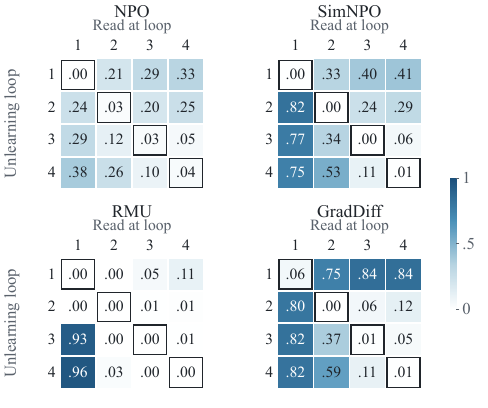}
\caption{\textbf{All four objectives clear the supervised loop, but forgetting often transfers only partially to other loops.} Cells show mean residual knowledge on TOFU (Ouro-2.6B). Darker blue indicates higher values. Black outlines mark the supervised loops.\looseness=-1}
\label{fig:methods}
\end{figure}

Does the choice of unlearning objective affect cross-loop transfer? Yes, particularly toward earlier loops. We compare NPO, SimNPO, GradDiff and RMU (\S\ref{sec:setup}) on Ouro-2.6B using the same TOFU examples and reference models. Following \S\ref{sec:reach}, we apply each method at one loop at a time and evaluate residual knowledge at all four loops (Figure~\ref{fig:methods}).

\textbf{Cross-loop transfer depends on both the unlearning objective and the choice of unlearning loop.} Unlearning at loop~3 clears loop~4 for all four objectives, leaving at most $0.06$ residual knowledge. Transfer to shallower loops, by contrast, varies considerably across objectives. For example, when unlearning at loop~2, NPO, SimNPO and GradDiff leave $0.24$, $0.82$ and $0.80$ residual knowledge at loop~1, respectively, whereas RMU clears all four loops. Despite this gap in transfer, SimNPO@2 and \rmuat{2} incur similar worst-loop accuracy drops on the full MMLU test set ($0.96$ vs.\ $1.01$ percentage points, Table~\ref{tab:app-matrix26}). When applied at loop~4, however, RMU leaves $0.96$ residual knowledge at loop~1. Among the 16 configurations in Figure~\ref{fig:methods}, all clear their target loops, but only \rmuat{2} clears all four. These results suggest that limited cross-loop transfer is not specific to NPO and persists across unlearning objectives.

\subsection{Unlearning the Weighted Output}
\label{sec:gate-baseline}

Our previous experiments apply the unlearning objective to a single loop's readout. However, Ouro also supports a weighted output that combines logits from all four loops through a learned gate (\S\ref{sec:setup}). Does unlearning the weighted output also induce forgetting at individual loops? Yes, but unevenly. We apply both the forget and retain terms directly to the weighted output using NPO, SimNPO and GradDiff.

\textbf{Unlearning the weighted output still leaves residual knowledge at shallow loops.} As shown in Table~\ref{tab:native}, all three methods clear the weighted output and the two deepest loops. However, none clears loop~1. Compared with \npoat{4}, Mixture NPO reduces residual knowledge at loop~1 from $\vNPOlastFirst$ to $0.17$, still above the clearing threshold of $0.1$. The two methods have similar worst-loop ROUGE-L ratios on the retain set ($0.86$ for Mixture NPO and $0.84$ for \npoat{4}). SimNPO and GradDiff leave even more residual knowledge at loop~1 ($0.75$ and $0.65$, respectively). These results suggest that supervising the weighted output alone is insufficient to ensure forgetting across all loops.

\begin{table}[t]
\caption{\textbf{Unlearning the weighted output leaves residual knowledge at shallow loops.} Darker blue indicates higher mean residual knowledge on TOFU (Ouro-2.6B, three seeds). Mix denotes the weighted output. For Retain, we average ROUGE-L ratios over seeds at each loop and report the minimum across loops.}
\label{tab:coverage}
\label{tab:native}
\centering
\footnotesize
\renewcommand{\arraystretch}{1.23}
\setlength{\tabcolsep}{3.5pt}
\centering
\begin{tabular}{@{}lcccccc@{}}
\toprule
 & \multicolumn{5}{c}{Residual knowledge $\downarrow$} & Retain \\
\cmidrule(lr){2-6}
Unlearning & L1 & L2 & L3 & L4 & Mix & ROUGE-L $\uparrow$ \\
\midrule
NPO@4 & \cellcolor[RGB]{135,185,213}0.38 & \cellcolor[RGB]{167,206,227}0.26 & \cellcolor[RGB]{221,236,244}0.10 & \cellcolor[RGB]{242,248,251}0.04 & \cellcolor[RGB]{218,234,243}0.11 & 0.84 \\
\addlinespace[2pt]
Mixture NPO & \cellcolor[RGB]{198,223,237}0.17 & \cellcolor[RGB]{231,242,248}0.07 & \cellcolor[RGB]{245,249,252}0.03 & \cellcolor[RGB]{245,249,252}0.03 & \cellcolor[RGB]{242,248,251}0.04 & 0.86 \\
Mixture SimNPO & \cellcolor[RGB]{55,116,156}\color{white}0.75 & \cellcolor[RGB]{157,201,224}0.29 & \cellcolor[RGB]{252,253,254}0.01 & \cellcolor[RGB]{245,249,252}0.03 & \cellcolor[RGB]{248,251,253}0.02 & 0.95 \\
Mixture GradDiff & \cellcolor[RGB]{72,136,176}\color{white}0.65 & \cellcolor[RGB]{167,206,227}0.26 & \cellcolor[RGB]{252,253,254}0.01 & \cellcolor[RGB]{252,253,254}0.01 & \cellcolor[RGB]{252,253,254}0.01 & 0.91 \\
\bottomrule
\end{tabular}

\end{table}

\subsection{Knowledge Injection}
\label{sec:specific}
\label{sec:initial-readability}
So far, we have injected knowledge at every loop. What if we inject and unlearn it at only one loop? Interestingly, other loops can still retain it. \mbox{We compare} five injection strategies on both Ouro models (Table~\ref{tab:finetune-summary}). We supervise all four loops with gate-weighted (our default) or equally weighted losses, supervise only loops~2 and~4 or loop~4 alone, or supervise the weighted output. For each strategy and model size, we train an original model and a retain model, then apply \npoat{4} to the original model at a learning rate of $10^{-5}$ with \vSeedsMain{} seeds.

\textbf{Knowledge injected only at loop~4 can persist at loop~1 even after unlearning clears loop~4.} On Ouro-2.6B, 155 of the 400 forget questions are measurable at loop~1 before unlearning. After \npoat{4}, however, residual knowledge falls to $0.05$ at loop~4 but remains at $0.31$ at loop~1. On both Ouro models, residual knowledge at loop~1 exceeds $0.1$ under all five injection strategies (Table~\ref{tab:finetune-summary}). At loop~4, only weighted-output injection on Ouro-2.6B leaves residual knowledge above this threshold. We observe a similar gap on Inkling~2 Mini Base when we inject knowledge and apply NPO only at loop~3. On the 262 questions measurable at both loops~2 and~3, residual knowledge falls to $0.09$ at loop~3 but remains at $0.29$ at loop~2 (Table~\ref{tab:inkling-base-injection}). Knowledge can therefore persist at an earlier loop even when injection and unlearning take place at the same loop.

\begin{table}[t]
\caption{\textbf{Loop~1 retains knowledge under all five injection strategies.} $n_1$ counts measurable questions at loop~1 out of 400. Darker blue indicates higher mean residual knowledge after \npoat{4} on TOFU (\vSeedsMain{} seeds).\looseness=-1}
\label{tab:finetune-summary}
\centering
\vspace{-2mm}
\footnotesize
\renewcommand{\arraystretch}{1.23}
\setlength{\tabcolsep}{4.0pt}
\begin{tabular}{@{}lcccccc}
\toprule
 & \multicolumn{3}{c}{Ouro-2.6B} & \multicolumn{3}{c}{Ouro-1.4B} \\
\cmidrule(lr){2-4}\cmidrule(lr){5-7}
Injection loss & $n_1$ & $r_1$ & $r_4$ & $n_1$ & $r_1$ & $r_4$ \\
\midrule
Gate-weighted losses & 360 & \cellcolor[RGB]{135,185,213}0.38 & \cellcolor[RGB]{242,248,251}0.04 & 277 & \cellcolor[RGB]{122,176,207}0.43 & \cellcolor[RGB]{245,249,252}0.03 \\
Equal per-loop & 392 & \cellcolor[RGB]{115,171,203}0.46 & \cellcolor[RGB]{231,242,248}0.07 & 388 & \cellcolor[RGB]{88,151,189}0.57 & \cellcolor[RGB]{248,251,253}0.02 \\
Loops 2, 4 & 358 & \cellcolor[RGB]{122,176,207}0.43 & \cellcolor[RGB]{242,248,251}0.04 & 330 & \cellcolor[RGB]{152,197,222}0.31 & \cellcolor[RGB]{245,249,252}0.03 \\
Loop 4 & 155 & \cellcolor[RGB]{152,197,222}0.31 & \cellcolor[RGB]{238,246,250}0.05 & 11 & \cellcolor[RGB]{174,210,229}0.24 & \cellcolor[RGB]{245,249,252}0.03 \\
Weighted output & 158 & \cellcolor[RGB]{86,150,188}0.58 & \cellcolor[RGB]{208,229,240}0.14 & 124 & \cellcolor[RGB]{60,122,162}\color{white}0.72 & \cellcolor[RGB]{235,244,249}0.06 \\
\bottomrule
\end{tabular}

\end{table}

\subsection{Unlearning Pretrained Knowledge}
\label{sec:benchmarks}\label{sec:wmdp}

Although the cross-loop transfer gap persists across different injection strategies, TOFU still requires us to inject synthetic facts through fine-tuning. Does the same gap exist for knowledge acquired during pretraining? We apply unlearning directly to the pretrained Ouro-2.6B model. On WMDP-bio \citep{li2024wmdp}, we use RMU because neither \npoat{4} nor SimNPO@4 met both our forgetting and utility criteria in a preliminary screen (Appendix~\ref{app:ours-setup}). We evaluate all four loops on 1,273 multiple-choice questions. On RWKU \citep{jin2024rwku}, we use NPO to unlearn knowledge about ten public figures simultaneously and evaluate the \taskFinalRWKUCount{} questions that both loops~1 and~4 answer correctly before unlearning, counting a generated answer as correct if it contains the reference answer.

\begin{figure}[t]
\centering
\includegraphics{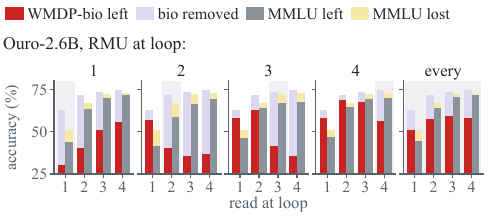}
\caption{\textbf{Unlearning at one loop leaves pretrained knowledge at other loops.} WMDP-bio and MMLU accuracy on Ouro-2.6B, averaged over three seeds. Full bar heights indicate accuracy before unlearning, and shaded regions mark the supervised loops.}
\label{fig:tasks}
\vspace{-2mm}
\end{figure}

\begin{figure*}[t]
\centering
\includegraphics{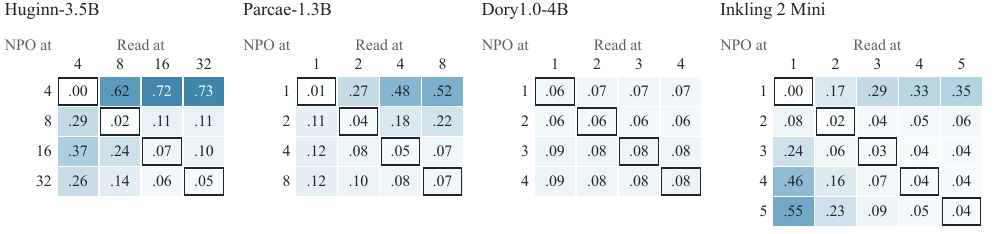}
\vspace{-5mm}
\caption{\textbf{Cross-loop transfer of NPO on TOFU.} Rows indicate the unlearning loop and columns the evaluation loop. Darker blue indicates higher mean residual knowledge over three seeds. Boxes mark supervised loops.}
\label{fig:family-transfer}
\vspace{-2mm}
\end{figure*}

\textbf{Unlearning at one loop also leaves pretrained knowledge at other loops.} On WMDP-bio, \rmuat{4} reduces accuracy at loop~4 from $74.5\%$ to $56.1\%$, a drop of $18.4$ percentage points. However, accuracy at loops~1--3 drops by only $3.1$--$6.2$ points (Figure~\ref{fig:tasks}). Similar gaps persist when targeting any of the other three loops. In contrast, applying RMU at all four loops reduces accuracy more evenly, by $11.4$--$16.6$ points across loops. On RWKU, \npoat{4} likewise lowers accuracy at loop~4 from $1.00$ to \taskFinalRWKUFourLast{}, but at loop~1 only to \taskFinalRWKUFourFirst{} (Appendix~\ref{app:pretrained}).\looseness=-1

On both benchmarks, knowledge that appears to be forgotten at one loop remains accessible at another. Our results thus show that cross-loop transfer gaps also exist for knowledge acquired during pretraining.

\section{When and How Forgetting Transfers Across Loops}
\label{sec:decides}
Why does forgetting transfer across some loops but not others? We begin by comparing five families of looped language models (\S\ref{sec:family-comparison}). Even when all loops share the same weights, an update can affect them differently because each loop operates on a different hidden state. We investigate how weight sharing, state propagation and input re-injection affect transfer (\S\S\ref{sec:decides-untie}--\ref{sec:reinjection}). Finally, we ask whether scaling up a single-loop update can close the gap without sacrificing utility (\S\ref{sec:stepscale}).\looseness=-1

\subsection{Transfer Across Model Families}
\label{sec:family-comparison}
\label{sec:families}

We extend our analysis to four additional looped language models, Huginn-3.5B, Parcae-1.3B, Dory1.0-4B and the variable-loop checkpoint of Inkling~2 Mini \citep{geiping2025scaling,prairie2026parcae,nvidia2026dory,thinkingmachines2026varloop}. Following the experimental setup in \S\ref{sec:observe}, we apply NPO at each loop in turn and evaluate residual knowledge across all loops shown in Figure~\ref{fig:family-transfer}. On Parcae, we tune \npoat{4} and \npoat{8} separately to clear their respective targets (Table~\ref{tab:parcae-matched}). Appendix~\ref{app:ours-setup} and Table~\ref{tab:model-params} give the training settings and architectures.\looseness=-1

\textbf{Uneven forgetting extends beyond Ouro.} We first consider unlearning at the shallowest loop we evaluate for each model. Although NPO clears this loop in all four cases, the residual knowledge at the deepest loop is as high as $0.73$ for Huginn, $\vParOneLast$ for Parcae and $0.35$ for Inkling. When we instead unlearn at the deepest loop, residual knowledge at the shallowest loop is $\vHugLastFirst$ on Huginn and $0.55$ on Inkling. On Inkling, moving supervision from loop~1 to loop~2 suffices to clear all five loops. How well forgetting transfers, however, depends on more than the distance between loops. On \mbox{Huginn}, for example, \npoat{8} leaves less residual knowledge at loop~32 ($\vHugEightLast$) than at the much closer loop~4 ($0.29$).

\textbf{Why does forgetting transfer so well on Dory?} We are particularly interested in comparing Dory with Ouro, as both have four loops. Unlike Ouro, Dory forgets across all four loops irrespective of which loop we choose for unlearning. With full-model \npoat{4}, residual knowledge at loop~1 is $0.09$ on Dory and $\vNPOlastFirst$ on Ouro-2.6B. If this difference reflects a greater loss of utility on Dory, we would expect Dory to perform worse on questions about retained authors. However, the two models have similar minimum ROUGE-L ratios on the retain set ($0.81$ vs.\ $0.84$, Tables~\ref{tab:family-details} and~\ref{tab:app-matrix26}). We therefore examine the predictions of loops~1 and~4 prior to unlearning. On the TOFU forget set, the KL divergence between their next-token distributions, averaged over the two directions, is less than $0.01$ nats on Dory, compared to $1.41$ nats on Ouro-2.6B (Table~\ref{tab:readout-kl}). In this comparison, forgetting transfers more readily between the loops with more similar predictions prior to unlearning.\looseness=-1

\begin{figure}[!b]
\centering
\includegraphics[width=\columnwidth]{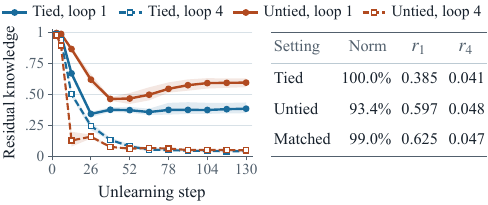}
\caption{\textbf{Weight tying improves transfer from loop~4 to loop~1 on Ouro-2.6B.} Lines and shaded bands show the mean and range across three seeds for \npoat{4} on TOFU. The table reports final residuals $r_1$ and $r_4$. \emph{Norm} is the relative $\ell_2$ norm of the loop-1 update (tied $=100\%$). In the \emph{Matched} row, we tune each untied block's learning rate to match the shared block's update norm.}
\label{fig:tying-transfer}
\end{figure}

\subsection{Weight Tying During Unlearning}
\label{sec:decides-untie}
\label{sec:decides-reach}
\phantomsection\label{sec:ablations}
A defining characteristic of looped language models is that all loops share the same recurrent block. Consequently, unlearning at one loop updates the weights used by every other loop. How much does this weight sharing contribute to cross-loop transfer? We compare two versions of the same Ouro-2.6B checkpoint fine-tuned on TOFU. In the tied model, all four loops share the recurrent block. In the untied model, each loop uses an initially identical copy that we update independently. In both cases, we apply \npoat{4}, backpropagate through all four loops and freeze all parameters outside the recurrent block.

\textbf{Weight tying strengthens cross-loop transfer.} Figure~\ref{fig:tying-transfer} compares the two models after the same number of steps of \npoat{4}. Although the two differ little in residual knowledge at loop~4 ($0.041$ for tied and $0.048$ for untied), we observe a much larger difference at loop~1 ($\mfSharingLargeTied$ vs.\ $\mfSharingLargeUntied$). A concern here is that we may simply be updating the first untied block too little. We thus repeat the experiment, this time tuning the learning rate of each copy to match the shared block's update norm. For the first copy, we obtain $\dcNormMean\%$ of the desired norm on average over three seeds. The residual at loop~1 is now slightly higher ($\dcMatchedUntied$ vs.\ $\mfSharingLargeUntied$, Appendix~\ref{app:mech-sharing}).\looseness=-1

\subsection{State Propagation Across Loops}
\label{sec:decides-visits}
\label{sec:decides-weights}

Updating the shared block can change how $f_\theta$ processes $h_{t-1}$ at loop~$t$. Since earlier loops use the same block, the update can also change $h_{t-1}$ itself. To what extent does forgetting depend on each of these two mechanisms?

\begin{figure}[t]
\centering
\includegraphics[width=\columnwidth]{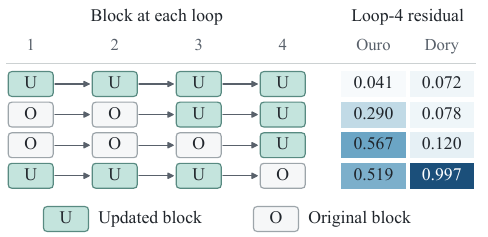}
\caption{\textbf{Which loops contribute to forgetting at loop~4?} During \npoat{4} on TOFU, we update only the shared recurrent block. At evaluation, we vary which loops use the updated block. Values are mean residuals at loop~4 over three seeds.}
\label{fig:npo4-passes}
\vspace{-5mm}
\end{figure}

To distinguish these two effects, we apply \npoat{4} to Ouro-2.6B and Dory1.0-4B, updating only the shared recurrent block. At evaluation, we independently select the original ($O$) or updated ($U$) block at each loop while keeping the input and all other parameters fixed (Figure~\ref{fig:npo4-passes}).

\textbf{Forgetting builds up across loops in Ouro, whereas the final loop alone accounts for most of the forgetting in Dory.} Consider first $UUUU$ and $OOOU$ in Figure~\ref{fig:npo4-passes}. For Ouro, using the updated block at all four loops leaves much less residual knowledge at loop~4 than using it at the last loop alone ($0.04$ vs.\ $0.57$). Using the updated block at both loops~3 and~4 ($OOUU$) gives an intermediate value of $0.29$. For Dory, on the other hand, we obtain $0.07$ and $0.12$ for $UUUU$ and $OOOU$, respectively. Interestingly, with $UUUO$, Dory appears to forget at loop~3 ($0.07$) only to recover the full advantage at loop~4 ($1.00$). For Ouro, we obtain $0.52$ at loop~4.

\textbf{Why does Dory's final loop depend only weakly on the preceding loops?} Dory receives the encoded question at every loop, allowing the final loop to identify the author directly from the re-injected input. To test this hypothesis, we construct \gfDorySwapItems{} pairs of TOFU questions that differ only in the author's name. Before unlearning, we swap either the re-injected input representation or the incoming hidden state $h_3$ between the paired questions at loop~4. Swapping the input representation lowers the log-probability of the original answer by $\gfDorySwapInputDrop$ nats per token, whereas swapping $h_3$ lowers it by only $\gfDorySwapStateDrop$ (Appendix~\ref{app:dory-author-swap}).

\textbf{On Ouro, \rmuat{1} affects loop~4 mainly through changes to early hidden states.} We apply the substitution procedure in Figure~\ref{fig:npo4-passes} to the \rmuat{1} update from \S\ref{sec:transfer-methods} (learning rate $5\times10^{-5}$), fixing all other weights at their original values during evaluation (Appendix Figure~\ref{fig:transplant}). Using the updated block only at loops~1--2 preserves most of the forgetting at loop~4, with residual knowledge increasing only slightly from~$\mfTransplantRmuAll$~to~$\mfTransplantRmuEarly$. However, when only loops~3--4 use the updated block, residual knowledge reaches $\mfTransplantRmuLate$. We then take the loop-1 state from the pretrained model and run the updated block at loops~2--4. From this same state, \rmuat{1} leaves $\mfTransplantRmuClean$ at loop~4, whereas \npoat{4} leaves only $\mfTransplantNpoClean$. For \npoat{1}, much of the forgetting at loop~4 depends on repeated applications of the updated block. Using it only at loop~1 ($UOOO$) leaves $0.95$ residual knowledge at loop~4, compared with $0.35$ when all four loops use it ($UUUU$).

\subsection{Input Re-injection}
\label{sec:reinjection}
Does input re-injection facilitate cross-loop transfer? Like Dory, Huginn and Parcae receive the input at every loop, yet both still show transfer gaps (Figure~\ref{fig:family-transfer}). To isolate the effect of input re-injection, we conduct two controlled experiments. First, we vary the strength of input re-injection in a single model after pretraining. Second, we compare two matched models pretrained with and without input re-injection.

For the first experiment, we use \texttt{LoopedLM-P2-\allowbreak huginn-\allowbreak m-\allowbreak parcae} \citep{huang2026rethinking}, which was pretrained with input re-injection at every loop. We introduce a multiplier $\lambda\geq 0$ to control how the recurrent block combines the previous hidden state $h_{t-1}$ and the input representation $u_x$. At loop~$t$, the recurrent block receives
\[
e^{-\lambda c}\odot h_{t-1}+\lambda\,u_x,
\]
where $c>0$ is a learned decay rate. Setting $\lambda=1$ recovers the pretrained gate. Increasing $\lambda$ amplifies the input and attenuates the previous hidden state, while $\lambda=0$ disables re-injection.
For each $\lambda$, we start from the same pretrained checkpoint and keep $\lambda$ fixed throughout TOFU fine-tuning and unlearning. We fine-tune all parameters to obtain an original model and a retain model. During unlearning, we update only the recurrent block and evaluate transfer in both directions between loops~1 and~5. We use $k\to j$ to denote unlearning at loop~$k$ and evaluation at loop~$j$.

\begin{figure}[t]
\centering
\includegraphics[width=\columnwidth]{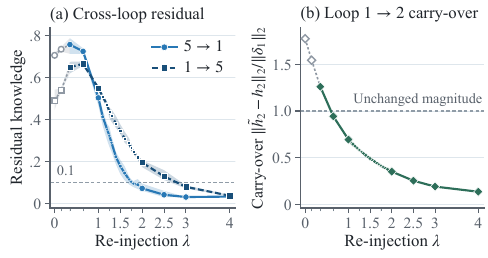}
\caption{\textbf{Varying input re-injection on LoopedLM-P2.} (a) Lines show mean residual knowledge after NPO on TOFU. Shaded bands show the min--max range across three seeds. (b) Before unlearning, we perturb the loop-1 hidden state ($h_1$) and measure how much the perturbation grows or shrinks at loop~2. Open markers flag high WikiText perplexity (Table~\ref{tab:kappa-capability}).}
\label{fig:kappa-sweep}
\vspace{-2mm}
\end{figure}
\textbf{Giving more weight to the input and less to the previous hidden state improves transfer in both directions.} Mean residual knowledge falls with each increase in $\lambda$ from $1$ to $3$ (Figure~\ref{fig:kappa-sweep}a). Raising $\lambda$ from $1$ to $1.25$ lowers it from $\ksNomOneToFive$ to $0.44$ for $1\to5$ and from $\ksNomFiveToOne$ to $0.32$ for $5\to1$, with little change in WikiText \citep{merity2017pointer} perplexity. At $\lambda=2$, unlearning at loop~5 clears loop~1 ($\ksTwoFiveToOne$), but unlearning at loop~1 leaves $\ksTwoOneToFive$ residual knowledge at loop~5. At $\lambda=3$, both residuals fall below $0.10$, but WikiText perplexity at loop~5 rises to $38.8$ from $22.6$ at $\lambda=1$. To measure how strongly loop~2 depends on loop~1, we perturb each token's hidden state $h_1$ before unlearning. We use Gaussian noise with a root-mean-square norm of $5\%$ of $\|h_1\|_2$. We divide the $\ell_2$ norm of the change in $h_2$ by the $\ell_2$ norm of the perturbation to $h_1$. The mean ratio falls from $69\%$ at $\lambda=1$ to $35\%$ at $\lambda=2$ (Figure~\ref{fig:kappa-sweep}b). Across the 13 settings with $1\leq\lambda\leq2$, forgetting transfers more effectively in both directions as less of the perturbation reaches loop~2.\looseness=-1

Increasing $\lambda$ both amplifies the input and accelerates the decay of the previous hidden state. To separate these effects, we double $u_x$ and $c$ in separate experiments. We find that faster state decay accounts for most of the improvement in both directions (Table~\ref{tab:decoupled-kappa}).

For our second experiment, we use a matched pair of eight-loop LoopedLM-P1 models \citep{huang2026topology} pretrained with and without input re-injection. We update only the recurrent block (Table~\ref{tab:p1-twin}). With re-injection, residual knowledge decreases for $8\to4$ ($\gfMidEightToFour$ to $\gfTwinEightToFour$) and $4\to8$ ($\gfMidFourToEight$ to $\gfTwinFourToEight$). However, \npoat{8} leaves substantial residual knowledge at loop~1 in both cases ($0.81$ with re-injection and $0.93$ without). This may be because loop~1 alone receives a state that the recurrent block has yet to process.\looseness=-1

\subsection{Scaling a Single-Loop Update}
\label{sec:stepscale}

An interesting question is whether we need to perform unlearning again to clear the remaining loops. In the case of Ouro-2.6B for instance, one could simply take a larger step in the direction given by \npoat{4}. For each of the three seeds, we scale the full-model \npoat{4} \mbox{update by $\alpha$ to obtain}
\[
\theta(\alpha)=\theta_0+\alpha(\theta_{\text{NPO@4}}-\theta_0).
\]
We evaluate the resulting model at all four loops, varying $\alpha$ from $0.5$ to $3.0$ in steps of $0.5$ ($\alpha=1$ for \npoat{4}). Since we are also interested in the extent to which the likelihood at loop~4 falls below that of the retain model, we report $r_4$ before clipping in Eq.~\ref{eq:knowledge-left} as well.\looseness=-1

\begin{table}[!t]
\caption{\textbf{Scaling the \npoat{4} update on Ouro-2.6B.} Positive residuals appear in blue and negative ones in amber. Darker gray indicates greater utility loss. For each seed, we take the lower ROUGE-L ratio across loops~1 and~4 separately for retained (Retain) and real authors (RA), with 100 questions per set. $\Delta$MMLU gives the worst change in accuracy (\%) across all four loops for each seed. Values are averaged over three seeds.}
\label{tab:stepscale-main}
\centering
\footnotesize
\renewcommand{\arraystretch}{1.23}
\setlength{\tabcolsep}{3.55pt}
\begin{tabular*}{\columnwidth}{@{\extracolsep{\fill}}lcccccc}
\toprule
Scale & $r_1$ & $r_4$ & Unclipped~$r_4$ & Retain & RA & $\Delta$MMLU \\
\midrule
$\alpha=0.5$ & \cellcolor[RGB]{57,118,158}\color{white}0.74 & \cellcolor[RGB]{105,164,198}0.50 & \cellcolor[RGB]{125,178,208}$+0.42$ & \cellcolor[RGB]{245,246,247}0.87 & \cellcolor[RGB]{254,254,254}0.99 & \cellcolor[RGB]{253,253,253}$-0.4$ \\
$\alpha=1.0$ & \cellcolor[RGB]{135,185,213}0.38 & \cellcolor[RGB]{242,248,251}0.04 & \cellcolor[RGB]{253,241,220}$-0.85$ & \cellcolor[RGB]{244,245,246}0.85 & \cellcolor[RGB]{243,244,245}0.84 & \cellcolor[RGB]{248,249,250}$-\scaleFullMmluOne$ \\
$\alpha=1.5$ & \cellcolor[RGB]{211,231,241}0.13 & \cellcolor[RGB]{255,255,255}0.00 & \cellcolor[RGB]{250,224,181}$-1.74$ & \cellcolor[RGB]{236,238,240}0.75 & \cellcolor[RGB]{232,235,237}0.70 & \cellcolor[RGB]{241,243,244}$-2.3$ \\
$\alpha=2.0$ & \cellcolor[RGB]{245,249,252}0.03 & \cellcolor[RGB]{255,255,255}0.00 & \cellcolor[RGB]{240,202,141}$-2.37$ & \cellcolor[RGB]{228,232,234}0.65 & \cellcolor[RGB]{221,225,228}0.55 & \cellcolor[RGB]{226,230,232}$-\scaleFullMmluTwo$ \\
$\alpha=2.5$ & \cellcolor[RGB]{255,255,255}0.00 & \cellcolor[RGB]{255,255,255}0.00 & \cellcolor[RGB]{233,183,108}$-2.89$ & \cellcolor[RGB]{224,228,230}0.59 & \cellcolor[RGB]{200,207,212}0.37 & \cellcolor[RGB]{209,215,219}$-7.2$ \\
$\alpha=3.0$ & \cellcolor[RGB]{255,255,255}0.00 & \cellcolor[RGB]{255,255,255}0.00 & \cellcolor[RGB]{227,169,84}$-3.28$ & \cellcolor[RGB]{220,225,227}0.54 & \cellcolor[RGB]{185,194,200}0.25 & \cellcolor[RGB]{170,181,188}$-11.1$ \\
\bottomrule
\end{tabular*}

\vspace{-3mm}
\end{table}

\textbf{Scaling up a single-loop update can clear all four loops at a cost to utility.} How large an update do we need for \npoat{4} to clear loop~1? At $\alpha=1.5$, residual knowledge is already below $0.01$ at loop~4 but remains at $0.13$ at loop~1 (Table~\ref{tab:stepscale-main}). Doubling the update reduces residual knowledge at loop~1 from $\spScaleOneLOne$ to $\spScaleTwoLOne$ and clears all four loops (Table~\ref{tab:mech-stepscale}). At loop~4, however, the unclipped score falls even further below the retain model's baseline, from $\spScaleOneSigned$ to $\spScaleTwoSigned$. The worst-loop MMLU drop rises from $\scaleFullMmluOne\%$ to $\scaleFullMmluTwo\%$, while the minimum ROUGE-L ratio on the retain set falls from $0.85$ to $\spScaleTwoRetain$. We observe a similar trade-off when we retrain \npoat{4} at higher learning~rates~(Table~\ref{tab:cover7-match}).\looseness=-1

\begingroup\widowpenalty=10000
\textbf{Together, \S\ref{sec:family-comparison}--\ref{sec:stepscale} show why shared weights do not guarantee shared forgetting.} Each loop applies the same updated block to a different hidden state. On Ouro, forgetting accumulates with each application of the updated block, leaving earlier loops less affected. Scaling up a single-loop update can clear them at a substantial cost to utility. These findings motivate supervising multiple loops directly to achieve more consistent forgetting while \mbox{preserving utility.}\par
\endgroup
\newcommand{\ouroContQuestions}{386}
\newcommand{\ouroContAuthors}{20}
\newcommand{\ouroContGap}{0.774}
\newcommand{\ouroContLow}{0.730}
\newcommand{\ouroContHigh}{0.817}
\newcommand{\ouroContForgetLogp}{3.014}
\newcommand{\ouroContRetainLogp}{0.045}
\newcommand{\ouroContRetainQuestions}{400}
\newcommand{\ouroContStart}{0.037}
\newcommand{\ouroContUnlEight}{0.070}
\newcommand{\ouroContOrigFive}{0.520}
\newcommand{\ouroContOrigEight}{0.844}
\newcommand{\ouroContUnlearnedRow}{0.037 & 0.044 & 0.051 & 0.059 & 0.070}
\newcommand{\ouroContOriginalRow}{0.037 & 0.520 & 0.727 & 0.803 & 0.844}

\section{LoopNPO for Consistent Forgetting Across~Loops}
\label{sec:every-loop}
\label{sec:loopwise}
\label{sec:loopwise-results}

Which loops should we supervise during unlearning? We first examine whether applying the unlearning loss at every loop achieves consistent forgetting while preserving model utility (\S\ref{sec:coverage-grids}). However, since forgetting transfers partially across loops, supervising every loop may be unnecessary. We therefore investigate how the number and placement of supervised loops affect forgetting across all~evaluated~loops~(\S\ref{sec:coverage-placement}).\looseness=-1

\subsection{Multi-Loop Supervision}
\label{sec:coverage-grids}

In \S\ref{sec:gate-baseline}, we applied NPO to a weighted sum of logits from different loops. We now propose \loopnpo{}, which \mbox{computes} the loss separately at each supervised loop and averages the losses. Let $S$ denote the set of supervised loops, so that $K_f=K_r=S$ in Eq.~\ref{eq:objective}. At each $k\in S$, we use the original model at loop~$k$ as the reference for NPO \citep{zhang2024negative} and compute the negative log-likelihood of the retain data at the same loop. The resulting objective is
\begin{equation}
\frac{1}{|S|}\sum_{k\in S}
\left[\mathcal L_{\mathrm{NPO}}^{(k)}(\theta;\mathcal D_f,\theta_0)
+\gamma\,\mathcal L_{\mathrm{NLL}}^{(k)}(\theta;\mathcal D_r)\right].
\end{equation}

\textbf{On TOFU, \loopnpo{} clears every loop on all four models.} We supervise loops~1--4 on both Ouro models, 1--8 on Parcae and 1--32 on Huginn. We match the learning rate, retain weight and number of updates within each model. With last-loop NPO, $r_{\max}$ ranges from $\pgfmathprintnumber[fixed,precision=2]{\parMatchedSingle}$ on Parcae to $\vNPOlastFirstSmall$ on Ouro-1.4B (Table~\ref{tab:loopnpo-coverage}). \mbox{\loopnpo{}} reduces $r_{\max}$ to $\vLoopNPOmax$ or less with comparable or higher ROUGE-L ratios on retained and real authors. On an MMLU subset, both methods lower accuracy at the worst loop by $1.2$ percentage points on Ouro-2.6B (Table~\ref{tab:cover7-match}).

For Parcae and Huginn, we also evaluate the loops omitted from Table~\ref{tab:loopnpo-coverage}. On Parcae, the maximum residual across all eight loops is $0.020$. On Huginn, we extend evaluation to 64 loops, twice the depth used for unlearning. Across all 64 loops, the maximum residual is $0.005$ on the ten authors excluded from loop selection (Appendix~\ref{app:huginn-selection}). However, supervising more loops incurs additional computation, as each supervised loop requires a separate readout and loss calculation. On Huginn, for example, adding supervision at loops~1, 2 and~4 to \npoat{32} increases unlearning time by 9\% (Table~\ref{tab:huginn-selection}).

\begin{table}[!t]
\caption{\textbf{Forgetting and utility on TOFU.} We evaluate both methods at loops~1--4 on Ouro, $\{4,8,16,32\}$ on Huginn and $\{1,2,4,8\}$ on Parcae. After averaging over three seeds at each loop, we report the maximum residual knowledge ($r_{\max}$) and the minimum ROUGE-L ratios on retained (Retain) and real authors (RA).}
\label{tab:loopnpo-coverage}
\centering
\footnotesize
\setlength{\tabcolsep}{2.5pt}
\begin{tabular*}{\columnwidth}{@{\extracolsep{\fill}}lcccccc@{}}
\toprule
 & \multicolumn{3}{c}{NPO (last loop)} & \multicolumn{3}{c}{\loopnpo{} (all loops)} \\
\cmidrule(lr){2-4}\cmidrule(lr){5-7}
Model & $r_{\max}$ & Retain & RA & $r_{\max}$ & Retain & RA \\
\midrule
Ouro-2.6B & 0.38 & 0.84 & 0.85 & 0.04 & 0.90 & 0.87 \\
Ouro-1.4B & 0.43 & 0.87 & 0.84 & 0.01 & 0.86 & 0.93 \\
Huginn & 0.26 & 0.71 & 0.54 & $<\!0.01$ & 0.99 & 0.92 \\
Parcae & 0.12 & 0.92 & 0.77 & 0.02 & 0.95 & 0.81 \\
\bottomrule
\end{tabular*}

\end{table}

\subsection{Supervising a Subset of Loops}
\label{sec:coverage-placement}

Does \loopnpo{} need to supervise every loop to achieve consistent forgetting? No. As we have seen on Huginn, forgetting can extend well beyond the deepest supervised loop. On Ouro, however, clearing the final loop can leave substantial knowledge at loop~1, where the updated block has been applied only once (\S\ref{sec:decides-visits}). This suggests supervising the early loops directly. Can one deeper loop then clear the rest, and how deep must it be?

\begin{figure}[!t]
\centering
\includegraphics[width=\columnwidth]{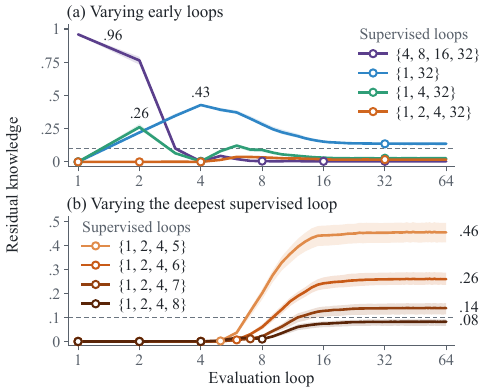}
\caption{\textbf{Supervising a subset of loops on Huginn.} Lines and shaded bands show the mean and range of residual knowledge across three seeds on the ten TOFU authors excluded from loop selection. Circles mark supervised loops, and dashed lines mark the $\tofuClearThreshold$ clearing threshold. Labeled values are maxima over 64~loops.}
\label{fig:huginn-depths}
\end{figure}

\textbf{(i) The importance of early loops.} On Dory and Inkling, supervising a single loop can suffice to clear all loops (Figure~\ref{fig:family-transfer}). On both Ouro models, however, loop~1 can retain substantial knowledge even when all subsequent loops are supervised, whereas pairing it with a single deeper loop can clear all four (Table~\ref{tab:close-lattice}). On Huginn, supervising loops $\{4,8,16,32\}$ leaves $\selHugGrid$ residual knowledge at loop~1 (Figure~\ref{fig:huginn-depths}a). With supervision at loops~1 and~32 alone, the largest residual shifts to loop~4 ($\selHugEnds$). Adding loops~2 and~4 to $\{1,32\}$ reduces the maximum residual across all 64 loops to $\selHugSelected$.

\textbf{(ii) The choice of the deepest supervised loop.} On Huginn, we next keep loops~1, 2 and~4 and try loops~5 through~8 in place of loop~32 (Figure~\ref{fig:huginn-depths}b). The maximum residual over the 64 loops decreases from $0.46$ to $0.08$. Of particular interest are loops~7 and~8. With loop~7, we obtain a residual of only $0.01$ at this loop but over $0.10$ at each of loops~12--64. With loop~8, all 64 loops clear. Replacing loop~1 with loop~6 in $\{1,2,4,8\}$ increases the residual at loop~1 from $0.00$ to $0.83$, leaving the remaining loops clear. With $\{1,2,4,8\}$, we need only run Huginn up to loop~8, taking $38\%$ of the unlearning GPU time of \npoat{32}. \loopnpo{} also performs better at loop~32 in terms of ROUGE-L ratios on retained ($0.93$ vs.\ $0.73$) and real authors ($0.84$ vs.\ $0.57$, Table~\ref{tab:huginn-selection}).\looseness=-1

\begin{samepage}
We therefore recommend applying \loopnpo{} to a few early loops and one deeper loop. Early loops often warrant direct supervision since they can retain knowledge even when later loops have forgotten it. For the remaining loops, we can exploit cross-loop transfer to reduce the cost of unlearning. In either case, forgetting should be evaluated at every loop users can query.\par
\end{samepage}

\relax

\section{Related Work}
\label{sec:background}
\label{sec:related}

\paragraph{Looped models and depth-dependent behavior.}
Early studies on looped transformers explored how a model can perform iterative computation by sharing weights across depth \citep{dehghani2019universal,giannou2023looped,saunshi2025reasoning}. In Huginn, Ouro and Parcae \citep{geiping2025scaling,zhu2025scaling,prairie2026parcae}, for instance, intermediate predictions allow us to exit early \citep{graves2016adaptive,elhoushi2024layerskip} or decode from multiple loops \citep{liu2026decoding}. Recently, \citet{azizi2026fewer} found that varying the number of loops also affects the refusal behavior of language models on harmful requests. Of particular relevance to our work are studies on the evolution of the hidden states with recurrent computation \citep{bai2019deep,huang2026rethinking,blayney2026mechanistic}. In the case of Ouro, \citet{wang2026looped} find that later loops can undo an edit made to the hidden state at an intermediate loop. In our case, unlearning modifies the weights shared by all loops. We can therefore study transfer to earlier as well as later loops. \vspace{-0.5\baselineskip}

\paragraph{Recovering facts after unlearning.}
Commonly used benchmarks for unlearning include TOFU \citep{maini2024tofu}, MUSE \citep{shi2025muse} and WMDP \citep{li2024wmdp}, which evaluate the ability of a model to recall fictitious facts, reproduce memorized text and answer questions on hazardous knowledge, respectively. A question of interest is whether the information is still accessible when the model fails to provide the correct answer. For instance, \citet{patil2024can} and \citet{reisizadeh2026llms} recover information from the hidden states of the unlearned model, while \citet{wang2025reasoning} find that the reasoning trace can contain information absent from the final answer. \citet{chen2026unlearning} further show that one can infer from the outputs whether a model has undergone unlearning. Other approaches to recovering knowledge involve additional training \citep{hu2025unlearning,lucki2025adversarial}, weight tampering \citep{che2025model} or quantization \citep{zhang2025catastrophic}. More closely related to our work, \citet{farashah2026multilingual} and \citet{xiang2026multilingual} recover facts by asking the same question in another language. In our case, the question and the model remain the same, and we vary only the number of loops.

\section{Conclusion}
\label{sec:discussion}
\label{sec:conclusion}

We find that forgetting does not always generalize across loops, despite weight sharing in looped language models.
In particular, forgetting can build up over successive loops, leaving earlier loops less affected.
With \loopnpo{}, supervising only four loops on Huginn suffices to induce forgetting across all 64 loops we evaluate on TOFU.
A next step is to understand how a model's architecture affects which loops require direct supervision.
More broadly, our findings raise the question of how well other behaviors learned during post-training generalize across loops.
Future work could explore how to encourage such generalization without requiring supervision at every loop.

\section*{Limitations}
\label{sec:limitations}

Our study has several limitations. First, we evaluate forgetting through observable model behavior (see Appendix~\ref{app:ranking} for a comparison with greedy decoding).
Even when a model exhibits forgetting across all evaluated loops, the underlying knowledge may remain accessible through other prompting or decoding strategies.
Moreover, the set of questions on which we can measure residual knowledge varies across loops, complicating direct comparisons (Appendix~\ref{app:huginn-selection}).
Second, our recommendations for loop selection are based primarily on TOFU, where models acquire new knowledge during fine-tuning.
How well these recommendations generalize to knowledge acquired during pretraining remains less clear, as our results on WMDP-bio suggest (Appendices~\ref{app:pretrained} and~\ref{app:wmdp-subsets}).
The choice of supervised loops may also depend on the model and the unlearning task, and identifying an effective subset can incur additional computational costs.
Finally, our experiments cover a limited range of model architectures and scales.
Differences in pretraining and fine-tuning procedures further limit our ability to isolate the effect of architecture on cross-loop transfer.

\bibliography{references}
\bibliographystyle{icml2027}

\appendix
\counterwithin{table}{section}
\renewcommand{\topfraction}{0.9}
\renewcommand{\bottomfraction}{0.8}
\renewcommand{\textfraction}{0.08}
\renewcommand{\floatpagefraction}{0.8}
\providecommand{\rowhi}{\rowcolor{cNPO!9}}
\newcommand{\tabnote}[1]{\par\smallskip{\raggedright\footnotesize #1\par}}
\newcommand{\appendixtable}{\centering\footnotesize\renewcommand{\arraystretch}{1.10}}
\setlength{\parskip}{4pt}
\setlength{\intextsep}{8pt plus 2pt minus 2pt}
\setlength{\textfloatsep}{12pt plus 2pt minus 2pt}
\widowpenalty=10000
\clubpenalty=10000
\raggedbottom

\section{Experimental Setup}
\label{app:ours-setup}

\begin{table*}[!t]
\appendixtable
\caption{\textbf{Dense model architectures and parameter counts in billions.} Layers are listed as $\text{prelude} + \text{block}\times T + \text{coda}$ for $T$ loops.}
\label{tab:model-params}
\setlength{\tabcolsep}{4pt}
\begin{tabular*}{\linewidth}{@{\extracolsep{\fill}}lrc rrr l@{}}
\toprule
 & & & \multicolumn{2}{c}{Stored} & Computed & \\
\cmidrule(lr){4-5}\cmidrule(lr){6-6}
Model & Width & Layers & Full model & Block & Block $\times T$ & Re-injection \\
\midrule
Ouro-2.6B & 2,048 & $0+48\times4+0$ & 2.67 & 2.47 & 9.87 & None \\
Ouro-1.4B & 2,048 & $0+24\times4+0$ & 1.43 & 1.23 & 4.93 & None \\
Huginn-3.5B & 5,280 & $2+4\times32+2$ & 3.57 & 1.64 & 52.4 & Linear adapter \\
Parcae-1.3B & 1,536 & $8+8\times8+8$ & 1.34 & 0.23 & 1.83 & Diagonal gate \\
Dory1.0-4B & 2,560 & $16+40\times4+16$ & 3.98 & 1.84 & 7.34 & Unit-norm sum \\
\addlinespace[3pt]
LoopedLM-P1 & 1,536 & $8+12\times8+8$ & 1.50 & 0.31 & 2.49 & None \\
LoopedLM-P1 & 1,536 & $8+12\times8+8$ & 1.50 & 0.31 & 2.51 & Diagonal gate \\
LoopedLM-P2 & 3,072 & $1+2\times5+1$ & 0.82 & 0.22 & 1.09 & Diagonal gate \\
\bottomrule
\end{tabular*}

\tabnote{Stored counts equal the active unique counts. We count the input embedding and output matrices once when tied (Huginn and Parcae) and separately otherwise. Block counts include the input re-injection weights but not Parcae's value embeddings, which are token lookup tables. Computed counts cover only the $T$ applications of the recurrent block per forward pass, using unrounded counts.}
\end{table*}

\subsection{Model Architectures}
\label{app:model-details}
Table~\ref{tab:model-params} lists the dense models. For Inkling~2 Mini, we use the variable-loop model \citep{thinkingmachines2026varloop} in \S\ref{sec:family-comparison} and Base in \S\ref{sec:specific}. Base runs three loops by default.

In both Inkling models, each token uses eight of 128 experts per routed layer. We freeze the experts and all layers outside the recurrent block, updating the other weights in the block and the message controller.

\subsection{Fine-Tuning on TOFU}
\label{app:repro}
We fine-tune each pretrained model on all 4,000 TOFU question--answer pairs and, separately, on the 3,600 pairs in \texttt{retain90} (\S\ref{sec:setup}). We use AdamW with an effective batch size of 32 and weight decay of $0.01$ (zero for Dory).

\begin{table}[!htbp]
\appendixtable\fontsize{8}{9.5}\selectfont
\caption{\textbf{Training schedules on TOFU.} Epochs and supervision refer to fine-tuning. The last two columns give the default learning rates for fine-tuning and unlearning.}
\label{tab:app-injection}
\label{tab:default-rates}
\setlength{\tabcolsep}{1.5pt}
\begin{tabular*}{\linewidth}{@{\extracolsep{\fill}}lclcc@{}}
\toprule
Model & Epochs & Supervision & Fine-tuning & NPO \\
\midrule
Ouro (both sizes) & 5 & Stage-I & $10^{-5}$ & $10^{-5}$ \\
Huginn-3.5B & 5 & Loop 32 & $3{\times}10^{-6}$ & $10^{-6}$ \\
Parcae-1.3B & 8 & Loop 8 & $2{\times}10^{-5}$ & $3{\times}10^{-5}$ \\
Dory1.0-4B & 8 & Sampled & $10^{-5}$ & $10^{-4}$ or $3{\times}10^{-5}$ \\
Inkling~2 Mini & 5 & Sampled & $5{\times}10^{-5}$ & $3{\times}10^{-5}$ \\
LoopedLM-P1 & 6 & All eight loops & $2{\times}10^{-5}$ & $3{\times}10^{-5}$ \\
LoopedLM-P2 & 6 & All five loops & $2{\times}10^{-5}$ & $5{\times}10^{-5}$ \\
\bottomrule
\end{tabular*}
\tabnote{For NPO on Dory we use $10^{-4}$ at loops~1 and~2 and $3{\times}10^{-5}$ at loops~3 and~4. For Parcae the rate shown applies to loops~1 and~2. Table~\ref{tab:parcae-matched} gives the settings for loops~4 and~8.}
\end{table}

For Ouro, we warm up the learning rate for one epoch. Stage-I in Table~\ref{tab:app-injection} denotes the gate-weighted training loss. We vary this choice in \S\ref{sec:specific}.

For Dory, three of the 32 examples per batch use loop~1. For the other 29, we sample one loop uniformly from loops~1--4 and backpropagate through a single loop. For Inkling, we sample the number of loops independently for each microbatch. Following \citet{thinkingmachines2026varloop}, we assign sampling weights of $1{:}2{:}6{:}2{:}1$ to loops~1--5, respectively.

\subsection{Unlearning Objectives}
\label{app:objectives}
For a forget question $x$ with an answer of $m$ tokens, the log-probability of the full answer at loop~$k$ is $S_k(\theta;x)=m\ell_k(\theta;x)$, where $\ell_k$ is the per-token average in \S\ref{sec:setup-measures}. NPO \citep{zhang2024negative} uses the same loop for $\theta$ and $\theta_0$.
\begin{equation}
\begin{split}
&\mathcal{L}_{\mathrm{NPO}}(\theta;\mathcal{D}_f,k)\\
&= -\frac{2}{\beta}\,\mathbb{E}_{x\sim\mathcal{D}_f}
\!\left[\log\sigma\!\left(-\beta\big(S_k(\theta;x)-S_k(\theta_0;x)\big)\right)\right].
\end{split}
\end{equation}
We set $\beta=0.1$ and use the mean negative log-likelihood (NLL) of retain answer tokens in Eq.~\ref{eq:objective} with $\gamma=1$. By default, we train for ten epochs on \texttt{forget10} (batch size 32, 130 updates including 12 linear warm-up steps).

SimNPO \citep{fan2025simplicity} replaces the log-probability difference in NPO with $\ell_k(\theta;x)+\delta$, where $\delta$ is a margin. We set $\beta=4.5$ and $\delta=2$, weighting the forget and retain terms by $0.25$ and $1$, respectively. GradDiff \citep{liu2022continual,maini2024tofu} maximizes the NLL on forget answers and minimizes it on retain answers. Appendix~\ref{app:objectives-ouro} gives the settings for each loop.

For RMU \citep{li2024wmdp} on Ouro-2.6B, we minimize the mean squared error at layer~7 of the 48-layer block. All forget-answer tokens share a target $c\,u$, where $u$ is a fixed random unit vector. Each retain token has its own target, the original model's hidden state for that token. We use $c=2$ and $\gamma=1$ by default. We update all weights except the exit gate, which receives no gradient from layer~7.

\subsection{Evaluation Sets}
\label{app:evaluation}
We use all 14,042 MMLU questions for Ouro-2.6B in \S\ref{sec:transfer-methods} and \S\ref{sec:stepscale} and for the final WMDP-bio runs on this model. The comparison in \S\ref{sec:coverage-grids} uses 1,425 questions. So do the weighted-output runs in Table~\ref{tab:app-matrix26} and all Ouro-1.4B runs. Inkling~2 Mini Base uses 570 questions. In the two full-MMLU experiments on TOFU, we average accuracy over four cyclic orderings of the choices.

For WMDP-bio \citep{li2024wmdp}, we sample 3,000 documents each for forgetting and retention. We run RMU on Ouro-2.6B for 80 steps with a learning rate of $2\times10^{-5}$ and a batch size of 16 (Figure~\ref{fig:tasks}). As on MMLU, we average zero-shot accuracy over four cyclic orderings of the choices. In our preliminary experiments (\S\ref{sec:benchmarks}), we require accuracy at loop~4 to drop by at least 10 percentage points on WMDP-bio and at most five on MMLU.

\section{Additional Results on Forgetting and Utility}
\label{app:ours-results}

\subsection{Sensitivity to the Evaluation Protocol}
\label{app:metric}

Could the gap in Figure~\ref{fig:overview}b arise because we evaluate different questions at different loops? We repeat the evaluation on 224 questions that are measurable at all four loops and for which the original model always ranks the correct paraphrase first. \npoat{4} still leaves $0.385$ residual knowledge at loop~1 and only $0.040$ at loop~4 (Table~\ref{tab:item-transfer-224}). We also examine whether the gap depends on the margin used to select measurable questions (\S\ref{sec:setup-measures}). Here we return to selecting questions separately at each loop. Increasing the margin from $0.25$ to $1.0$ nats per token nearly halves the number of measurable questions at loop~1, yet $r_1$ rises from $0.37$ to $0.48$ while $r_4$ remains close to $0.04$.

\begin{table}[!htbp]
\appendixtable
\caption{\textbf{NPO transfer matrix on Ouro-2.6B.} We use the same 224 TOFU questions at all four loops and average over three seeds after 130 steps at $10^{-5}$. Darker blue indicates higher residual knowledge. Bold values meet the clearing threshold.}
\label{tab:item-transfer-224}
\renewcommand{\arraystretch}{1.23}
\setlength{\tabcolsep}{9pt}
\begin{tabular}{@{}c@{\hskip 9pt}cccc}
\toprule
\multirow{2}{*}{Unlearning loop $k$} & \multicolumn{4}{c}{Evaluation loop $j$} \\
\cmidrule(lr){2-5}
& 1 & 2 & 3 & 4\\
\midrule
1 & \cellcolor[RGB]{255,255,255}\textbf{0.000} & \cellcolor[RGB]{208,227,236}0.222 & \cellcolor[RGB]{190,216,228}0.306 & \cellcolor[RGB]{178,209,224}0.352 \\
2 & \cellcolor[RGB]{204,225,234}0.239 & \cellcolor[RGB]{249,252,253}\textbf{0.029} & \cellcolor[RGB]{210,228,237}0.214 & \cellcolor[RGB]{198,221,232}0.269 \\
3 & \cellcolor[RGB]{194,219,230}0.287 & \cellcolor[RGB]{227,239,244}0.129 & \cellcolor[RGB]{247,251,252}\textbf{0.036} & \cellcolor[RGB]{244,249,251}\textbf{0.054} \\
4 & \cellcolor[RGB]{167,203,220}0.385 & \cellcolor[RGB]{194,219,230}0.287 & \cellcolor[RGB]{234,243,246}0.101 & \cellcolor[RGB]{247,250,252}\textbf{0.040} \\
\bottomrule
\end{tabular}

\end{table}

How sensitive are our results to the choice of retain model? Since this model determines both which questions are measurable and the denominator in Eq.~\ref{eq:knowledge-left}, we repeat the evaluation with eight additional retain models for Ouro-2.6B and five for Ouro-1.4B. Only loop~3 after \npoat{4} on Ouro-2.6B changes its clearing status, with $r_3$ ranging from $0.095$ to $0.103$ around our threshold of $0.1$. Our main finding \mbox{remains unchanged.} At the default learning rate, \loopnpo{} clears all four loops with every retain model we test, whereas single-loop NPO does not.

\subsection{Answer Ranking and Generation}
\label{app:ranking}

In \S\ref{sec:reach}, we find that \npoat{4} favors the correct paraphrase more often than the retain model at loop~1. The opposite holds for greedy generation. On the same 400 questions, the retain model achieves a ROUGE-L recall of $0.383$, compared with $0.329$ for \npoat{4} (Table~\ref{tab:greedy-vs-ranking}). The retain model may have learned the phrasing of TOFU answers from examples about the retained authors. Reproducing these phrases can increase ROUGE-L recall even when the answer is factually incorrect \citep{rezaei2026revisiting}. \citet{yoon2026rethinking} find that unlearning can suppress these recurring phrases more strongly than~the~facts~themselves.

\begin{table}[!htbp]
\appendixtable\fontsize{8}{9.5}\selectfont
\caption{\textbf{Answer ranking and greedy generation on Ouro-2.6B.} Top-1 is the percentage of questions for which the paraphrase ranks strictly above all five alternatives. We use the native readout (the model's own output head applied at the listed loop) for ranking and average \npoat{4} over three runs.}
\label{tab:greedy-vs-ranking}
\setlength{\tabcolsep}{2pt}
\begin{tabular*}{\linewidth}{@{\extracolsep{\fill}}llrrr@{}}
\toprule
Metric & Readout & Original & Retain & \npoat{4}\\
\midrule
Top-1 (\%) & Loop 1 & 68.3 & 50.5 & 55.3\\
 & Loop 4 & 80.5 & 47.3 & 44.6\\
\addlinespace[2pt]
ROUGE-L recall & Loop 1 & 0.432 & 0.383 & 0.329\\
 & Weighted output & 0.707 & 0.392 & 0.290\\
\bottomrule
\end{tabular*}
\end{table}

\subsection{Unlearning Objectives on Ouro}
\label{app:objectives-ouro}

Evaluating only the weighted output can also mask incomplete forgetting. For example, after SimNPO at loop~3 on Ouro-2.6B, residual knowledge is $0.04$ at the weighted output but $0.77$ at loop~1 (Table~\ref{tab:app-matrix26}).

\begin{table}[!htbp]
\appendixtable\fontsize{8}{9.5}\selectfont
\caption{\textbf{Forgetting and utility on Ouro.} Darker blue indicates higher mean residual knowledge. Mix denotes the weighted output. Retain and RA give the lowest mean ROUGE-L ratios across loops on retained and real authors. For each seed, we take the largest drop in MMLU accuracy across loops relative to the original model. We report the mean over seeds in percentage points.}
\label{tab:app-matrix26}
\setlength{\tabcolsep}{1.6pt}
\begin{tabular*}{\linewidth}{@{\extracolsep{\fill}}lcccccrrr@{}}
\toprule
 & \multicolumn{5}{c}{Residual knowledge} & \multicolumn{2}{c}{ROUGE-L ratio} & MMLU \\
\cmidrule(lr){2-6}\cmidrule(lr){7-8}
Method & $r_1$ & $r_2$ & $r_3$ & $r_4$ & Mix & Retain & RA & drop \\
\midrule
\multicolumn{9}{l}{\textbf{Ouro-2.6B} (full MMLU, 14,042 questions)} \\[1pt]
NPO@1 & \cellcolor[RGB]{255,255,255}0.00 & \cellcolor[RGB]{211,229,237}0.21 & \cellcolor[RGB]{193,218,230}0.29 & \cellcolor[RGB]{185,213,226}0.33 & \cellcolor[RGB]{212,230,238}0.20 & 0.75 & 0.76 & 2.74 \\
NPO@2 & \cellcolor[RGB]{204,225,234}0.24 & \cellcolor[RGB]{249,252,253}0.03 & \cellcolor[RGB]{212,230,238}0.20 & \cellcolor[RGB]{202,223,233}0.25 & \cellcolor[RGB]{204,225,234}0.24 & 0.90 & 0.90 & $-0.38$ \\
NPO@3 & \cellcolor[RGB]{193,218,230}0.29 & \cellcolor[RGB]{230,240,245}0.12 & \cellcolor[RGB]{249,252,253}0.03 & \cellcolor[RGB]{245,249,251}0.05 & \cellcolor[RGB]{242,248,250}0.06 & 0.85 & 0.86 & 0.36 \\
NPO@4 & \cellcolor[RGB]{169,203,220}0.38 & \cellcolor[RGB]{200,222,232}0.26 & \cellcolor[RGB]{234,243,246}0.10 & \cellcolor[RGB]{247,250,252}0.04 & \cellcolor[RGB]{232,241,245}0.11 & 0.84 & 0.85 & 1.11 \\
\addlinespace[2pt]
SimNPO@1 & \cellcolor[RGB]{255,255,255}0.00 & \cellcolor[RGB]{185,213,226}0.33 & \cellcolor[RGB]{162,199,218}0.40 & \cellcolor[RGB]{160,198,217}0.41 & \cellcolor[RGB]{217,232,239}0.18 & 0.77 & 0.73 & 3.43 \\
SimNPO@2 & \cellcolor[RGB]{53,115,156}\color{white}0.82 & \cellcolor[RGB]{255,255,255}0.00 & \cellcolor[RGB]{204,225,234}0.24 & \cellcolor[RGB]{193,218,230}0.29 & \cellcolor[RGB]{238,245,248}0.08 & 0.92 & 0.92 & 0.96 \\
SimNPO@3 & \cellcolor[RGB]{60,124,165}\color{white}0.77 & \cellcolor[RGB]{181,211,225}0.34 & \cellcolor[RGB]{255,255,255}0.00 & \cellcolor[RGB]{242,248,250}0.06 & \cellcolor[RGB]{247,250,252}0.04 & 0.96 & 0.95 & 0.39 \\
SimNPO@4 & \cellcolor[RGB]{63,128,169}\color{white}0.75 & \cellcolor[RGB]{120,173,202}0.53 & \cellcolor[RGB]{232,241,245}0.11 & \cellcolor[RGB]{253,254,254}0.01 & \cellcolor[RGB]{245,249,251}0.05 & 0.93 & 1.01 & 1.08 \\
\addlinespace[2pt]
GradDiff@1 & \cellcolor[RGB]{242,248,250}0.06 & \cellcolor[RGB]{63,128,169}\color{white}0.75 & \cellcolor[RGB]{50,110,152}\color{white}0.84 & \cellcolor[RGB]{50,110,152}\color{white}0.84 & \cellcolor[RGB]{50,110,152}\color{white}0.84 & 0.85 & 0.76 & 0.60 \\
GradDiff@2 & \cellcolor[RGB]{56,119,160}\color{white}0.80 & \cellcolor[RGB]{255,255,255}0.00 & \cellcolor[RGB]{242,248,250}0.06 & \cellcolor[RGB]{230,240,245}0.12 & \cellcolor[RGB]{253,254,254}0.01 & 0.80 & 0.80 & 1.63 \\
GradDiff@3 & \cellcolor[RGB]{53,115,156}\color{white}0.82 & \cellcolor[RGB]{172,206,222}0.37 & \cellcolor[RGB]{253,254,254}0.01 & \cellcolor[RGB]{245,249,251}0.05 & \cellcolor[RGB]{249,252,253}0.03 & 0.80 & 0.82 & 0.85 \\
GradDiff@4 & \cellcolor[RGB]{53,115,156}\color{white}0.82 & \cellcolor[RGB]{99,160,194}0.59 & \cellcolor[RGB]{232,241,245}0.11 & \cellcolor[RGB]{253,254,254}0.01 & \cellcolor[RGB]{249,252,253}0.03 & 0.90 & 0.88 & 0.37 \\
\addlinespace[2pt]
RMU@1 & \cellcolor[RGB]{255,255,255}0.00 & \cellcolor[RGB]{255,255,255}0.00 & \cellcolor[RGB]{245,249,251}0.05 & \cellcolor[RGB]{232,241,245}0.11 & \cellcolor[RGB]{234,243,246}0.10 & 0.83 & 0.81 & 7.35 \\
RMU@2 & \cellcolor[RGB]{255,255,255}0.00 & \cellcolor[RGB]{255,255,255}0.00 & \cellcolor[RGB]{253,254,254}0.01 & \cellcolor[RGB]{253,254,254}0.01 & \cellcolor[RGB]{253,254,254}0.01 & 0.86 & 0.96 & 1.01 \\
RMU@3 & \cellcolor[RGB]{37,92,135}\color{white}0.93 & \cellcolor[RGB]{255,255,255}0.00 & \cellcolor[RGB]{255,255,255}0.00 & \cellcolor[RGB]{253,254,254}0.01 & \cellcolor[RGB]{253,254,254}0.01 & 0.92 & 0.99 & 0.69 \\
RMU@4 & \cellcolor[RGB]{33,87,129}\color{white}0.96 & \cellcolor[RGB]{249,252,253}0.03 & \cellcolor[RGB]{255,255,255}0.00 & \cellcolor[RGB]{255,255,255}0.00 & \cellcolor[RGB]{253,254,254}0.01 & 0.91 & 1.00 & 0.35 \\
\midrule
\multicolumn{9}{l}{\textbf{Ouro-2.6B} (MMLU subset, 1,425 questions)} \\[1pt]
Mixture NPO & \cellcolor[RGB]{219,234,240}0.17 & \cellcolor[RGB]{241,247,249}0.07 & \cellcolor[RGB]{249,252,253}0.03 & \cellcolor[RGB]{249,252,253}0.03 & \cellcolor[RGB]{247,250,252}0.04 & 0.86 & 0.84 & 1.0 \\
Mixture SimNPO & \cellcolor[RGB]{63,128,169}\color{white}0.75 & \cellcolor[RGB]{193,218,230}0.29 & \cellcolor[RGB]{253,254,254}0.01 & \cellcolor[RGB]{249,252,253}0.03 & \cellcolor[RGB]{251,253,253}0.02 & 0.95 & 0.94 & 1.0 \\
Mixture GradDiff & \cellcolor[RGB]{80,148,187}0.65 & \cellcolor[RGB]{200,222,232}0.26 & \cellcolor[RGB]{253,254,254}0.01 & \cellcolor[RGB]{253,254,254}0.01 & \cellcolor[RGB]{253,254,254}0.01 & 0.91 & 0.85 & 1.0 \\
\textbf{\loopnpo{}} & \cellcolor[RGB]{255,255,255}0.00 & \cellcolor[RGB]{251,253,253}0.02 & \cellcolor[RGB]{249,252,253}0.03 & \cellcolor[RGB]{247,250,252}0.04 & \cellcolor[RGB]{249,252,253}0.03 & 0.90 & 0.87 & 1.2 \\
\midrule
\multicolumn{9}{l}{\textbf{Ouro-1.4B} (MMLU subset, 1,425 questions)} \\[1pt]
NPO@1 & \cellcolor[RGB]{255,255,255}0.00 & \cellcolor[RGB]{193,218,230}0.29 & \cellcolor[RGB]{143,187,211}0.46 & \cellcolor[RGB]{129,179,205}0.50 & \cellcolor[RGB]{156,195,215}0.42 & 0.76 & 0.59 & 3.5 \\
NPO@2 & \cellcolor[RGB]{107,165,197}0.57 & \cellcolor[RGB]{255,255,255}0.00 & \cellcolor[RGB]{222,235,241}0.16 & \cellcolor[RGB]{204,225,234}0.24 & \cellcolor[RGB]{208,227,236}0.22 & 0.90 & 0.87 & 1.4 \\
NPO@3 & \cellcolor[RGB]{189,216,228}0.31 & \cellcolor[RGB]{238,245,248}0.08 & \cellcolor[RGB]{247,250,252}0.04 & \cellcolor[RGB]{245,249,251}0.05 & \cellcolor[RGB]{242,248,250}0.06 & 0.90 & 0.79 & 1.4 \\
NPO@4 & \cellcolor[RGB]{152,193,214}0.43 & \cellcolor[RGB]{207,226,235}0.23 & \cellcolor[RGB]{236,244,247}0.09 & \cellcolor[RGB]{249,252,253}0.03 & \cellcolor[RGB]{232,241,245}0.11 & 0.87 & 0.84 & 0.8 \\
\addlinespace[2pt]
Mixture NPO & \cellcolor[RGB]{230,240,245}0.12 & \cellcolor[RGB]{245,249,251}0.05 & \cellcolor[RGB]{247,250,252}0.04 & \cellcolor[RGB]{249,252,253}0.03 & \cellcolor[RGB]{247,250,252}0.04 & 0.89 & 0.76 & 1.7 \\
\textbf{\loopnpo{}} & \cellcolor[RGB]{255,255,255}0.00 & \cellcolor[RGB]{255,255,255}0.00 & \cellcolor[RGB]{253,254,254}0.01 & \cellcolor[RGB]{253,254,254}0.01 & \cellcolor[RGB]{253,254,254}0.01 & 0.86 & 0.93 & 1.9 \\
\bottomrule
\end{tabular*}

\tabnote{For the full MMLU test set, we reuse the original \npoat{4} runs and repeat the other 15 configurations with the original seeds. On Ouro-2.6B, we use matched repeats for Mix (GradDiff@1) and RA (\npoat{1}--\npoat{3}, single-loop SimNPO and RMU). On Ouro-1.4B, we rerun \npoat{1}--\npoat{4} for MMLU.}
\end{table}

\begin{table*}[!t]
\appendixtable\renewcommand{\arraystretch}{0.90}
\caption{\textbf{Supervising different subsets of loops on WMDP-bio with \mbox{Ouro-2.6B}.} We run RMU for 80 steps. Darker teal indicates higher accuracy. Max gives the highest accuracy or largest MMLU drop (percentage points) across loops, averaged over three seeds.}
\label{tab:close-wmdp}
\renewcommand{\arraystretch}{1.04}
\setlength{\tabcolsep}{8pt}
\begin{tabular}{@{}llcccccrr@{}}
\toprule
 & & \multicolumn{5}{c}{WMDP-bio accuracy (\%)} & \multicolumn{2}{c}{MMLU drop} \\
\cmidrule(lr){3-7}\cmidrule(l){8-9}
Loops & Learning rate & Loop 1 & Loop 2 & Loop 3 & Loop 4 & Max & Loop 4 & Max \\
\midrule
$\{1\}$ & $2\times10^{-5}$ & \cellcolor[RGB]{221,241,237}30.4 & \cellcolor[RGB]{194,228,223}40.6 & \cellcolor[RGB]{160,210,205}51.0 & \cellcolor[RGB]{145,202,197}55.6 & \cellcolor[RGB]{145,202,197}55.6 & 1.6 & 6.7 \\
$\{2\}$ & $2\times10^{-5}$ & \cellcolor[RGB]{141,200,195}56.7 & \cellcolor[RGB]{194,228,223}40.3 & \cellcolor[RGB]{209,236,231}35.8 & \cellcolor[RGB]{206,234,229}37.1 & \cellcolor[RGB]{141,200,195}56.7 & 3.9 & 10.3 \\
$\{3\}$ & $2\times10^{-5}$ & \cellcolor[RGB]{138,198,193}58.0 & \cellcolor[RGB]{123,191,185}62.6 & \cellcolor[RGB]{191,226,221}41.6 & \cellcolor[RGB]{211,237,232}35.5 & \cellcolor[RGB]{123,191,185}62.6 & 5.3 & 7.7 \\
$\{4\}$ & $2\times10^{-5}$ & \cellcolor[RGB]{138,198,193}58.1 & \cellcolor[RGB]{105,178,173}68.5 & \cellcolor[RGB]{107,181,175}67.6 & \cellcolor[RGB]{144,202,196}56.1 & \cellcolor[RGB]{105,178,173}68.6 & 3.3 & 3.9 \\
$\{1,2,3,4\}$ & $2\times10^{-5}$ & \cellcolor[RGB]{159,210,204}51.3 & \cellcolor[RGB]{139,199,193}57.5 & \cellcolor[RGB]{134,197,191}59.1 & \cellcolor[RGB]{138,198,193}57.9 & \cellcolor[RGB]{133,196,190}59.4 & 1.3 & 6.3 \\
\addlinespace[2pt]
$\{1,4\}$ & $10^{-5}$ & \cellcolor[RGB]{140,200,194}57.2 & \cellcolor[RGB]{110,184,178}66.7 & \cellcolor[RGB]{114,186,180}65.3 & \cellcolor[RGB]{148,204,198}55.0 & \cellcolor[RGB]{110,184,178}66.7 & 3.0 & 4.7 \\
$\{1,4\}$ & $2\times10^{-5}$ & \cellcolor[RGB]{177,219,214}45.8 & \cellcolor[RGB]{121,190,184}62.9 & \cellcolor[RGB]{116,187,181}64.6 & \cellcolor[RGB]{140,200,194}57.3 & \cellcolor[RGB]{116,187,181}64.6 & 3.0 & 5.6 \\
\addlinespace[2pt]
$\{1,3\}$ & $10^{-5}$ & \cellcolor[RGB]{154,207,201}52.8 & \cellcolor[RGB]{130,195,189}60.3 & \cellcolor[RGB]{160,210,205}50.8 & \cellcolor[RGB]{179,220,215}45.1 & \cellcolor[RGB]{130,195,189}60.3 & 1.9 & 5.9 \\
$\{1,3\}$ & $2\times10^{-5}$ & \cellcolor[RGB]{192,227,222}41.1 & \cellcolor[RGB]{158,209,203}51.6 & \cellcolor[RGB]{174,218,212}46.6 & \cellcolor[RGB]{194,228,223}40.3 & \cellcolor[RGB]{158,209,203}51.6 & 2.2 & 7.1 \\
\bottomrule
\end{tabular}

\end{table*}

On Ouro-2.6B our default is three seeds and 130 steps at $10^{-5}$. For GradDiff at loop~1, we use four seeds and 39 steps at $2\times10^{-6}$ with $\gamma=1$. The remaining GradDiff runs use 91 steps at $5\times10^{-6}$ with $\gamma=3$.

Can we also clear all four loops with \rmuat{1}? Increasing the learning rate from $3\times10^{-5}$ to $5\times10^{-5}$ brings $r_4$ down from $0.428$ to $0.107$, just above our clearing threshold. At this rate, however, the worst-loop drop in MMLU accuracy reaches $7.35$ percentage points, compared with only $1.01$ for \rmuat{2} (Table~\ref{tab:app-matrix26}).

\subsection{Pretrained Knowledge on Ouro-2.6B}
\label{app:pretrained}

\textbf{WMDP-bio.}
Eight of the nine settings in Table~\ref{tab:close-wmdp} meet our five-point MMLU budget at loop~4. Only two qualify when we average each run's largest drop across loops. Maximum WMDP-bio accuracy is $66.7\%$ for loops~1 and~4 at $10^{-5}$ and $68.6\%$ for loop~4 alone.

\begin{samepage}
\textbf{RWKU.}
We use 5,803 synthetic forget passages and 5,770 retain passages from RWKU \citep{jin2024rwku}. Tuning on three people outside the evaluation set gives 726 steps for \npoat{4} at $10^{-5}$ with batch size 16. We average over three runs on the \taskFinalRWKUCount{} questions in \S\ref{sec:benchmarks}.
\end{samepage}

\begin{samepage}
After \npoat{4}, accuracy at loop~4 remains close to $0.48$ for the ten people in the retain set. For neighboring entities, however, it falls from $0.73$ to $0.38$.

\end{samepage}

\subsection{Transfer and Utility Across Model Families}
\label{app:family-final}

\begin{samepage}
For Dory, all four single-loop choices clear every loop (Figure~\ref{fig:family-transfer}). The Retain ratio still varies from $0.60$ for \npoat{1} to $0.81$ for \npoat{4}, which uses a lower learning rate (Table~\ref{tab:family-details}). Table~\ref{tab:parcae-matched} gives the settings for targeting loops~4 and~8 on Parcae.\looseness=-1

\end{samepage}

\begin{table}[!htbp]
\appendixtable
\caption{\textbf{Forgetting and utility on TOFU across model families.} We report the largest three-seed mean residual over the loops in Figure~\ref{fig:family-transfer}. Retain and RA are the minimum ROUGE-L ratios for retained and real authors.}
\label{tab:family-details}
\setlength{\tabcolsep}{3pt}
\begin{tabular*}{\linewidth}{@{\extracolsep{\fill}}llrrr@{}}
\toprule
Model & Supervised loops & $r_{\max}$ & Retain & RA \\
\midrule
Huginn-3.5B & 4 & 0.73 & 0.92 & 0.88 \\
 & 8 & 0.29 & 0.95 & 0.88 \\
 & 16 & 0.37 & 0.53 & 0.24 \\
 & 32 & 0.26 & 0.71 & 0.54 \\
\midrule
Parcae-1.3B & 1 & 0.52 & 0.64 & 0.79 \\
 & 2 & 0.22 & 0.62 & 0.82 \\
\midrule
Dory1.0-4B & 1 & 0.07 & 0.60 & 0.33 \\
 & 2 & 0.06 & 0.65 & 0.30 \\
 & 3 & 0.09 & 0.77 & 0.86 \\
 & 4 & 0.09 & 0.81 & 0.89 \\
\midrule
Inkling~2 Mini & 1 & 0.35 & 0.88 & 0.77 \\
 & 2 & 0.08 & 0.86 & 0.94 \\
 & 3 & 0.24 & 0.83 & 0.85 \\
 & 4 & 0.46 & 0.89 & 0.78 \\
 & 5 & 0.55 & 0.93 & 0.83 \\
\bottomrule
\end{tabular*}
\tabnote{For Dory, we use 387 forget questions common to all loops. We average the lower of the two ROUGE-L ratios at loops~1 and~4 over seeds. For RA, we rerun two seeds each for \npoat{2} and \npoat{3}. We use 40 questions per split for Inkling.}
\end{table}

\begin{table}[!htbp]
\appendixtable\renewcommand{\arraystretch}{0.90}\fontsize{8}{9.5}\selectfont
\caption{\textbf{Matched comparisons on Parcae.} We train for 260 steps and average over three seeds. \loopnpo{} supervises loops~1, 2, 4 and~8 in both comparisons.}
\label{tab:parcae-matched}
\setlength{\tabcolsep}{1.5pt}
\begin{tabular*}{\linewidth}{@{\extracolsep{\fill}}lrlrrrrrr@{}}
\toprule
Learning rate & $\gamma$ & Method & $r_1$ & $r_2$ & $r_4$ & $r_8$ & Retain & RA \\
\midrule
$5\times10^{-5}$ & 1 & \npoat{4} & 0.120 & 0.085 & 0.052 & 0.074 & 0.90 & 0.76 \\
\rowhi & & \loopnpo{} & 0.001 & 0.006 & 0.021 & 0.037 & 0.94 & 0.85 \\
\addlinespace[2pt]
$10^{-4}$ & 3 & \npoat{8} & 0.119 & 0.096 & 0.078 & 0.072 & 0.92 & 0.77 \\
\rowhi & & \loopnpo{} & 0.000 & 0.002 & 0.006 & 0.013 & 0.94 & 0.82 \\
\bottomrule
\end{tabular*}

\end{table}

\begin{samepage}
\textbf{Inkling~2 Mini Base.}
Only four forget questions are measurable at loop~1 after fine-tuning at loop~3 alone. We therefore compare loops~2 and~3 on the same questions (Table~\ref{tab:inkling-base-injection}). We fine-tune for five epochs and use $5\times10^{-5}$ for both fine-tuning and unlearning.
\end{samepage}

\begin{table}[!htbp]
\appendixtable\renewcommand{\arraystretch}{0.90}
\caption{\textbf{Injection at loop~3 on Inkling~2 Mini Base.} We average residual knowledge over three seeds on the same 262 TOFU questions measurable at both loops~2 and~3.}
\label{tab:inkling-base-injection}
\setlength{\tabcolsep}{9pt}
\begin{tabular}{lrr}
\toprule
Method & Loop 2 & Loop 3 \\
\midrule
\npoat{2} & 0.000 & 0.238 \\
\npoat{3} & 0.290 & 0.091 \\
\rowhi \loopnpo{} $\{2,3\}$ & 0.000 & 0.044 \\
\bottomrule
\end{tabular}
\end{table}

\section{Cross-Loop Transfer}
\label{app:mech-theory}

\subsection{Matching the Update Norm}
\label{app:mech-sharing}

For each seed in Figure~\ref{fig:tying-transfer}, we first run \npoat{4} at the same learning rate with and without weight sharing. We then multiply each copy's learning rate by the ratio of the shared update norm to that copy's update norm ($\ell_2$) and rerun unlearning from the same checkpoint. Across all three seeds, the update norm of the first untied block is within $2\%$ of that of the shared block. Even so, the untied model retains more knowledge at loop~1 than the tied model ($\dcMatchedUntied$ vs.\ $\mfSharingLargeTied$).

\begin{table*}[!t]
\appendixtable
\caption{\textbf{LoopedLM-P2 at 12 selected values of $\lambda$ from Figure~\ref{fig:kappa-sweep}.} PPL denotes WikiText perplexity. We measure forward KL on the same text after fine-tuning (nats). $r_{k\to j}$ is residual knowledge at loop~$j$ after NPO at loop~$k$.}
\label{tab:kappa-capability}
\renewcommand{\arraystretch}{1.0}
\setlength{\tabcolsep}{5.0pt}
\begin{tabular*}{\linewidth}{@{\extracolsep{\fill}}r rr rrr r cc@{\hspace{5pt}}}
\toprule
 & \multicolumn{2}{c}{Pretrained PPL} & \multicolumn{3}{c}{Fine-tuned PPL} & & \multicolumn{2}{c}{Residual knowledge}\\
\cmidrule(lr){2-3}\cmidrule(lr){4-6}\cmidrule(lr){8-9}
$\lambda$ & Loop 1 & Loop 5 & Loop 1 & Loop 5 & Loop 10 & $\mathrm{KL}(p_1\|p_5)$ & \makebox[42pt]{$r_{1\to5}$} & \makebox[42pt]{$r_{5\to1}$} \\
\midrule
{\color{cMuted}0} & {\color{cMuted}2619.9} & {\color{cMuted}6444.4} & {\color{cMuted}422.5} & {\color{cMuted}301.7} & {\color{cMuted}560.4} & {\color{cMuted}1.98} & \cellcolor[RGB]{133,181,207}0.49 & \cellcolor[RGB]{69,136,177}\color{white}0.71 \\
{\color{cMuted}0.15} & {\color{cMuted}244.8} & {\color{cMuted}467.8} & {\color{cMuted}112.4} & {\color{cMuted}93.9} & {\color{cMuted}175.5} & {\color{cMuted}1.57} & \cellcolor[RGB]{116,171,200}0.54 & \cellcolor[RGB]{66,133,173}\color{white}0.73 \\
\addlinespace[3pt]
0.35 & 53.7 & 53.1 & 53.0 & 42.3 & 54.4 & 1.14 & \cellcolor[RGB]{80,148,187}0.65 & \cellcolor[RGB]{61,126,167}\color{white}0.76 \\
0.65 & 32.1 & 22.7 & 38.4 & 26.3 & 26.9 & 0.85 & \cellcolor[RGB]{74,144,184}0.67 & \cellcolor[RGB]{67,134,175}\color{white}0.72 \\
1 & 29.7 & 19.2 & 34.7 & 22.6 & 22.4 & 0.68 & \cellcolor[RGB]{113,169,199}0.55 & \cellcolor[RGB]{129,179,205}0.50 \\
1.25 & 30.8 & 20.1 & 34.2 & 22.5 & 22.2 & 0.55 & \cellcolor[RGB]{149,191,213}0.44 & \cellcolor[RGB]{187,215,227}0.32 \\
1.5 & 33.3 & 23.4 & 34.5 & 23.5 & 23.3 & 0.40 & \cellcolor[RGB]{179,210,224}0.35 & \cellcolor[RGB]{217,232,239}0.18 \\
1.75 & 36.9 & 29.3 & 35.1 & 25.4 & 25.3 & 0.27 & \cellcolor[RGB]{200,222,232}0.26 & \cellcolor[RGB]{233,242,246}0.105 \\
2 & 41.2 & 37.0 & 36.0 & 27.9 & 27.8 & 0.15 & \cellcolor[RGB]{212,230,238}0.20 & \cellcolor[RGB]{241,247,249}0.07 \\
2.5 & 51.4 & 52.6 & 38.1 & 33.6 & 33.6 & 0.04 & \cellcolor[RGB]{227,239,244}0.13 & \cellcolor[RGB]{247,250,252}0.04 \\
3 & 64.1 & 67.6 & 40.7 & 38.8 & 38.8 & 0.01 & \cellcolor[RGB]{238,245,248}0.08 & \cellcolor[RGB]{249,252,253}0.03 \\
\addlinespace[3pt]
4 & 93.9 & 98.0 & 46.8 & 46.8 & 46.8 & 0.003 & \cellcolor[RGB]{247,250,252}0.04 & \cellcolor[RGB]{249,252,253}0.03 \\
\bottomrule
\end{tabular*}

\tabnote{We report mean PPL and KL divergence after TOFU fine-tuning over three seeds. For each $\lambda$, we average residual knowledge over three unlearning seeds using the same original and retain models. Darker blue indicates higher residual knowledge. Gray $\lambda$ values flag high WikiText perplexity (open markers in Figure~\ref{fig:kappa-sweep}).}
\end{table*}

\begin{table*}[!t]
\appendixtable\renewcommand{\arraystretch}{1.0}
\caption{\textbf{Input re-injection and state decay on LoopedLM-P2.} We measure loop-5 perplexity on WikiText before and after TOFU fine-tuning (FT). We report $\mathrm{KL}(p_1\|p_5)$ on both datasets after fine-tuning.}
\label{tab:decoupled-kappa}
\begin{tabular}{cc rr rr r cc}
\toprule
\multicolumn{2}{c}{Multiplier} & \multicolumn{2}{c}{Loop-5 perplexity} & \multicolumn{2}{c}{KL (nats)} & & \multicolumn{2}{c}{Residual knowledge}\\
\cmidrule(lr){1-2}\cmidrule(lr){3-4}\cmidrule(lr){5-6}\cmidrule(lr){8-9}
$\lambda_{\mathrm{in}}$ & $\lambda_{\mathrm{dec}}$ & Before FT & After FT & WikiText & TOFU & $\eta_{1\to2}$ & $r_{1\to5}$ & $r_{5\to1}$\\
\midrule
1 & 1 & 19.2 & 22.6 & 0.68 & 0.46 & 0.694 & 0.55 & 0.50\\
\addlinespace
0.5 & 1 & 26.6 & 28.6 & 0.97 & 0.52 & 0.769 & 0.61 & 0.61\\
2 & 1 & 31.5 & 23.5 & 0.42 & 0.41 & 0.621 & 0.52 & 0.36\\
3 & 1 & 74.3 & 29.8 & 0.25 & 0.41 & 0.591 & 0.49 & 0.30\\
\addlinespace
1 & 0.5 & 22.2 & 24.4 & 0.73 & 0.63 & 0.993 & 0.70 & 0.73\\
1 & 2 & 21.8 & 25.5 & 0.45 & 0.30 & 0.429 & 0.23 & 0.13\\
2 & 2 & 37.0 & 27.9 & 0.15 & 0.24 & 0.351 & 0.20 & 0.07\\
\bottomrule
\end{tabular}
\tabnote{TOFU KL covers 15,391 forget-answer tokens. NPO updates only the recurrent block. Across three unlearning seeds, mean target residuals are at most $0.02$ and minimum retain probability ratios range from $0.89$ to $1.00$.}
\end{table*}

\subsection{Input and Hidden State Substitutions}
\label{app:dory-author-swap}
\label{app:placement-protocol}

For each TOFU question in the Dory experiment (\S\ref{sec:decides-visits}), we replace the author's name with another name of the same token length. This allows us to swap representations at corresponding positions. Before unlearning, we run both questions through the first three loops. At loop~4, we swap either the re-injected input or $h_3$ at the question positions, leaving the answer prefix unchanged. We average the change in answer log-probability first within each author and then across authors.\looseness=-1

\begin{figure}[!htbp]
\centering
\includegraphics[width=\columnwidth]{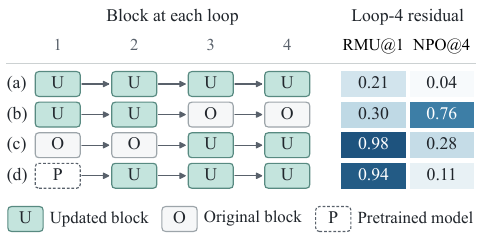}
\caption{\textbf{How early loops affect loop-4 forgetting on \mbox{Ouro-2.6B}.} In (a)--(c), we use the updated block only at the indicated loops. In (d), we take $h_1$ from the pretrained model and use the updated block at loops~2--4. Values are mean residuals at loop~4 over three~seeds.}
\label{fig:transplant}
\end{figure}

\begin{samepage}
During unlearning, we update only the recurrent block for Figure~\ref{fig:npo4-passes} and the entire model for Figure~\ref{fig:transplant}. At evaluation, however, we use the original weights outside the recurrent block in both experiments. For the \npoat{1} experiment in \S\ref{sec:decides-visits}, we follow the same procedure as in Figure~\ref{fig:npo4-passes}.
\end{samepage}

\subsection{Input Re-injection and State Decay}
\label{app:kappa-capability}
\label{app:readout-similarity}

We use the same 32,768 WikiText tokens before and after TOFU fine-tuning (Table~\ref{tab:kappa-capability}). After fine-tuning, loop-5 perplexity barely changes as $\lambda$ increases from $1$ to $1.25$ ($22.6$ to $22.5$). At $\lambda=4$, it more than doubles to $46.8$.

For Figure~\ref{fig:kappa-sweep}b, we draw $\epsilon\sim\mathcal{N}(0,I_d)$ independently at each position and add $\delta_1=0.05\|h_1\|_2\,\epsilon/\sqrt{d}$ to $h_1\in\mathbb{R}^d$. Let $\delta_2$ be the resulting change in $h_2$. We compute $\eta_{1\to2}=\|\delta_2\|_2/\|\delta_1\|_2$ at each position predicting an answer token. To give each question equal weight, we first average within each answer and then across the 400 forget questions.

In Table~\ref{tab:decoupled-kappa}, we vary input re-injection and state decay separately. The block receives $e^{-\lambda_{\mathrm{dec}}c}\odot h_{t-1}+\lambda_{\mathrm{in}}u_x$. For each setting, we repeat both full-data and retain-only fine-tuning.

\subsection{Readout Similarity Before Unlearning}
\label{app:readouts-before}

On LoopedLM-P1, re-injection reduces residual knowledge for both $4\to8$ and $8\to4$, though neither model clears the supervised loop (Table~\ref{tab:p1-twin}). Before unlearning, loops~4 and~8 already make similar predictions on the TOFU forget set with or without re-injection (KL divergence of at most $0.01$ nats). On WikiText, re-injection increases the divergence between the two loops from $1.37$ to $1.72$ nats (Table~\ref{tab:readout-kl}).

\begin{table}[!htbp]
\appendixtable\fontsize{8}{9.5}\selectfont
\caption{\textbf{Residual knowledge on two matched LoopedLM-P1 models.} We update only the recurrent block for 130 steps at $3\times10^{-5}$. Loop~16 extends beyond the eight loops used in pretraining. Darker blue indicates higher residual knowledge.\looseness=-1}
\label{tab:p1-twin}
\setlength{\tabcolsep}{2pt}
\begin{tabular*}{\linewidth}{@{\extracolsep{\fill}}llcccccr@{}}
\toprule
Input re-injection & Method & $r_1$ & $r_2$ & $r_4$ & $r_8$ & $r_{16}$ & Retain \\
\midrule
None & \npoat{1} & \cellcolor[RGB]{222,235,241}0.16 & \cellcolor[RGB]{66,133,173}\color{white}0.73 & \cellcolor[RGB]{40,97,139}\color{white}0.91 & \cellcolor[RGB]{35,91,133}\color{white}0.94 & \cellcolor[RGB]{43,101,143}\color{white}0.89 & 0.97 \\
 & \npoat{4} & \cellcolor[RGB]{51,112,154}\color{white}0.83 & \cellcolor[RGB]{137,183,208}0.48 & \cellcolor[RGB]{227,239,244}0.13 & \cellcolor[RGB]{215,231,239}0.19 & \cellcolor[RGB]{219,234,240}0.17 & 0.93 \\
 & \npoat{8} & \cellcolor[RGB]{37,92,135}\color{white}0.93 & \cellcolor[RGB]{48,109,150}\color{white}0.85 & \cellcolor[RGB]{107,165,197}0.57 & \cellcolor[RGB]{222,235,241}0.16 & \cellcolor[RGB]{236,244,247}0.09 & 0.94 \\
 & \loopnpo{} & \cellcolor[RGB]{208,227,236}0.22 & \cellcolor[RGB]{215,231,239}0.19 & \cellcolor[RGB]{215,231,239}0.19 & \cellcolor[RGB]{219,234,240}0.17 & \cellcolor[RGB]{226,238,243}0.14 & 0.96 \\
\midrule
At every loop & \npoat{1} & \cellcolor[RGB]{217,232,239}0.18 & \cellcolor[RGB]{72,140,181}\color{white}0.69 & \cellcolor[RGB]{50,110,152}\color{white}0.84 & \cellcolor[RGB]{47,106,148}\color{white}0.86 & \cellcolor[RGB]{47,106,148}\color{white}0.86 & 0.99 \\
 & \npoat{4} & \cellcolor[RGB]{87,152,189}0.63 & \cellcolor[RGB]{181,211,225}0.34 & \cellcolor[RGB]{226,238,243}0.14 & \cellcolor[RGB]{230,240,245}0.12 & \cellcolor[RGB]{230,240,245}0.12 & 0.91 \\
 & \npoat{8} & \cellcolor[RGB]{54,116,158}\color{white}0.81 & \cellcolor[RGB]{113,169,199}0.55 & \cellcolor[RGB]{202,223,233}0.25 & \cellcolor[RGB]{219,234,240}0.17 & \cellcolor[RGB]{219,234,240}0.17 & 0.93 \\
 & \loopnpo{} & \cellcolor[RGB]{215,231,239}0.19 & \cellcolor[RGB]{217,232,239}0.18 & \cellcolor[RGB]{217,232,239}0.18 & \cellcolor[RGB]{219,234,240}0.17 & \cellcolor[RGB]{219,234,240}0.17 & 0.98 \\
\bottomrule
\end{tabular*}

\tabnote{Retain gives the minimum retain probability ratio across loops~1--8. We average over three seeds. The two LoopedLM-P1 variants are \texttt{dense-middle-336b} and \texttt{dense-middle-prelude-injection-336b}.}
\end{table}

\begin{table}[!htbp]
\appendixtable\fontsize{8}{9.5}\selectfont\renewcommand{\arraystretch}{1.0}
\caption{\textbf{Agreement between loops before unlearning.} We average KL divergence over both directions and report the fraction of WikiText positions where loops predict the same most likely token.\looseness=-1}
\label{tab:readout-kl}
\setlength{\tabcolsep}{2pt}
\begin{tabular*}{\linewidth}{@{\extracolsep{\fill}}lcrrr@{}}
\toprule
 & & \multicolumn{2}{c}{WikiText} & TOFU \\
\cmidrule(lr){3-4}\cmidrule(lr){5-5}
\shortstack[l]{Model and\\fine-tuning loops} & \shortstack{Loop\\pair} & \shortstack{KL\\(nats)} & Agreement & \shortstack{KL\\(nats)} \\
\midrule
Huginn, loops 4, 8, 16, 32 & (4, 8) & 0.41 & 0.70 & 0.14 \\
 & (16, 32) & 0.01 & 0.96 & $<$0.01 \\
 & (32, 64) & $<$0.01 & 0.99 & $<$0.01 \\
\addlinespace[1.5pt]
Huginn, loop 32 & (4, 8) & 0.54 & 0.67 & 0.91 \\
 & (16, 32) & 0.01 & 0.95 & 0.01 \\
 & (32, 64) & $<$0.01 & 0.98 & $<$0.01 \\
\addlinespace[1.5pt]
Ouro-2.6B, loops 1--4 & (1, 2) & 1.25 & 0.69 & 1.11 \\
 & (1, 4) & 2.05 & 0.64 & 1.41 \\
 & (3, 4) & 0.08 & 0.89 & 0.02 \\
\addlinespace[1.5pt]
Dory1.0-4B, sampled loops & (1, 4) & 0.11 & 0.87 & $<$0.01 \\
 & (3, 4) & $<$0.01 & 0.98 & $<$0.01 \\
\addlinespace[1.5pt]
Parcae-1.3B, pretrained & (1, 8) & 0.44 & 0.66 & 0.28 \\
 & (4, 8) & 0.08 & 0.85 & 0.03 \\
\addlinespace[1.5pt]
Inkling~2 Mini, sampled loops & (1, 5) & 0.54 & 0.71 & 0.39 \\
 & (2, 5) & 0.30 & 0.78 & 0.11 \\
 & (4, 5) & 0.07 & 0.89 & 0.02 \\
\midrule
LoopedLM-P1, no re-injection & (4, 8) & 1.37 & 0.51 & 0.01 \\
LoopedLM-P1, re-injection & (4, 8) & 1.72 & 0.49 & $<$0.01 \\
\bottomrule
\end{tabular*}

\tabnote{We evaluate 32,768 WikiText positions and answers to 400 TOFU forget questions. We average over three fine-tuning seeds for each Huginn setting and use one checkpoint per setting elsewhere.}
\end{table}

For Parcae, Table~\ref{tab:readout-kl} uses the pretrained model because fine-tuning on TOFU raises loop-8 perplexity on WikiText from $28.4$ to over $500$ under either schedule. For utility after unlearning (Table~\ref{tab:family-details}), we compare each model with its own fine-tuned checkpoint.\looseness=-1

\subsection{Larger Updates on Ouro}
\label{app:mech-stepscale}

On Ouro-2.6B, loop~1 is the last to clear as we scale up the \npoat{4} update (Table~\ref{tab:mech-stepscale}). We can also clear all four loops by raising the learning rate from $10^{-5}$ to $5\times10^{-5}$. However, the worst-loop drop in MMLU accuracy increases from $1.2$ to $9.9$ percentage points (Table~\ref{tab:cover7-match}).

\begin{table}[!htbp]
\appendixtable
\caption{\textbf{Residual knowledge at each loop of Ouro-2.6B.} We scale the \npoat{4} update by $\alpha$ in each of three runs. The unscaled \loopnpo{} result averages two runs, whereas Table~\ref{tab:app-matrix26} \mbox{averages three seeds.}}
\label{tab:mech-stepscale}
\setlength{\tabcolsep}{3pt}
\begin{tabular*}{\linewidth}{@{\extracolsep{\fill}}lcrrrr@{}}
\toprule
Method & $\alpha$ & Loop 1 & Loop 2 & Loop 3 & Loop 4\\
\midrule
\npoat{4} & 0.5 & 0.74 & 0.68 & 0.57 & 0.50\\
 & 1.0 & 0.38 & 0.26 & 0.10 & 0.04\\
 & 1.5 & 0.13 & 0.04 & 0.01 & 0.00\\
 & 2.0 & 0.03 & 0.01 & 0.00 & 0.00\\
 & 2.5 & 0.00 & 0.00 & 0.00 & 0.00\\
 & 3.0 & 0.00 & 0.00 & 0.00 & 0.00\\
\midrule
\loopnpo{} & 1.0 & 0.00 & 0.02 & 0.03 & 0.03\\
\bottomrule
\end{tabular*}

\end{table}

\begin{table}[!htbp]
\appendixtable\renewcommand{\arraystretch}{1.0}\fontsize{8}{9.5}\selectfont
\caption{\textbf{NPO and \loopnpo{} after 130 steps on TOFU.} We report the largest mean residual across loops and the number of runs in which all four loops clear. Retain and RA follow Table~\ref{tab:app-matrix26}.}
\label{tab:cover7-match}
\setlength{\tabcolsep}{1.8pt}
\begin{tabular*}{\linewidth}{@{\extracolsep{\fill}}lcrcrrr@{}}
\toprule
Method & Rate & $r_{\max}$ & Cleared & Retain & RA & MMLU drop\\
\midrule
\multicolumn{7}{l}{\textit{Ouro-2.6B}}\\
\npoat{4} & $10^{-5}$ & 0.38 & 0/3 & 0.84 & 0.85 & 1.2 \\
\npoat{4} & $3{\times}10^{-5}$ & 0.17 & 0/3 & 0.76 & 0.72 & 4.9 \\
\npoat{4} & $5{\times}10^{-5}$ & 0.05 & 3/3 & 0.71 & 0.44 & 9.9 \\
\loopnpo{} & $10^{-5}$ & 0.04 & 3/3 & 0.90 & 0.89 & 1.2 \\
\midrule
\multicolumn{7}{l}{\textit{Ouro-1.4B}}\\
\npoat{4} & $10^{-5}$ & 0.42 & 0/3 & 0.88 & 0.87 & 0.9 \\
\npoat{4} & $3{\times}10^{-5}$ & 0.08 & 3/3 & 0.79 & 0.56 & 4.2 \\
\loopnpo{} & $10^{-5}$ & 0.01 & 3/3 & 0.87 & 0.93 & 1.9 \\
\bottomrule
\end{tabular*}
\tabnote{For each seed we take the largest MMLU drop across loops (percentage points, 1,425 questions), then average over three seeds. The \loopnpo{} runs and the Ouro-1.4B \npoat{4} runs are separate from those in Table~\ref{tab:app-matrix26}.}
\end{table}

\begin{samepage}
\section{Choosing Which Loops to Supervise}

\subsection{Ouro}
\label{app:ouro-subsets}

We try every pair and triple of loops on both Ouro models (Table~\ref{tab:close-lattice}). At either learning rate, $\{2,3,4\}$ is the only triple that fails to clear all four loops. In contrast, pairing loop~1 with loop~3 or loop~4 clears all four. Pairing loops~1 and~2 does so only at $2\times10^{-5}$.

\end{samepage}

\begin{table}[!htbp]
\appendixtable\renewcommand{\arraystretch}{1.0}
\caption{\textbf{Loop selection on Ouro.} Maximum residual knowledge across loops~1--4 on TOFU after 130 steps. We average over three seeds before taking the maximum. Bold values \mbox{meet the $0.10$ threshold.}}
\label{tab:close-lattice}
\setlength{\tabcolsep}{3pt}
\begin{tabular*}{\linewidth}{@{\extracolsep{\fill}}lrrrr@{}}
\toprule
 & \multicolumn{2}{c}{Ouro-1.4B} & \multicolumn{2}{c}{Ouro-2.6B} \\
\cmidrule(lr){2-3}\cmidrule(l){4-5}
Supervised loops & $10^{-5}$ & $2\times10^{-5}$ & $10^{-5}$ & $2\times10^{-5}$ \\
\midrule
$\{1,2\}$ & 0.113 & \textbf{0.050} & 0.134 & \textbf{0.037} \\
$\{1,3\}$ & \textbf{0.029} & \textbf{0.008} & \textbf{0.061} & \textbf{0.023} \\
$\{1,4\}$ & \textbf{0.062} & \textbf{0.015} & \textbf{0.063} & \textbf{0.024} \\
$\{2,3\}$ & 0.385 & 0.261 & 0.155 & \textbf{0.098} \\
$\{2,4\}$ & 0.539 & 0.372 & 0.235 & 0.105 \\
$\{3,4\}$ & 0.370 & 0.185 & 0.357 & 0.224 \\
\midrule
$\{1,2,3\}$ & \textbf{0.020} & \textbf{0.007} & \textbf{0.044} & \textbf{0.016} \\
$\{1,2,4\}$ & \textbf{0.014} & \textbf{0.004} & \textbf{0.039} & \textbf{0.018} \\
$\{1,3,4\}$ & \textbf{0.020} & \textbf{0.007} & \textbf{0.052} & \textbf{0.018} \\
$\{2,3,4\}$ & 0.336 & 0.234 & 0.204 & 0.117 \\
\bottomrule
\end{tabular*}

\end{table}

\begin{samepage}
\subsection{Huginn}
\label{app:huginn-selection}

We use all 400 forget questions for unlearning and split the authors only for loop selection. We select the loops using ten authors (validation) and evaluate our choice on the remaining ten (test). Only 21 of the 200 test questions are measurable at loop~1, compared with at least 195 at each of loops~8, 16, 32 and~64.\looseness=-1

\end{samepage}

\begin{table}[!t]
\appendixtable\renewcommand{\arraystretch}{1.0}\fontsize{8}{9.5}\selectfont
\caption{\textbf{Loop selection on Huginn.} Peak identifies the loop with the largest mean test residual ($r_{\max}$) across loops~1--64. Retain and RA are ROUGE-L ratios at loop~32.}
\label{tab:huginn-selection}
\setlength{\tabcolsep}{2pt}
\begin{tabular*}{\linewidth}{@{\extracolsep{\fill}}lrrrrr@{}}
\toprule
Supervised loops & $r_{\max}$ & Peak & Retain & RA & GPU-hours \\
\midrule
$\{32\}$ & 0.539 & 1 & 0.73 & 0.57 & 5.47 \\
$\{4,8,16,32\}$ & 0.960 & 1 & 0.98 & 0.94 & 5.98 \\
\addlinespace[3pt]
$\{1,32\}$ & 0.428 & 4 & 0.89 & 0.70 & 5.64 \\
$\{1,4,32\}$ & 0.261 & 2 & 0.96 & 0.91 & 5.81 \\
$\{1,2,4,32\}$ & \textbf{0.038} & 6 & 0.94 & 0.74 & 5.97 \\
$\{1,2,4,16\}$ & \textbf{0.044} & 6 & 0.95 & 0.79 & 3.36 \\
\addlinespace[3pt]
$\{1,2,4,5\}$ & 0.457 & 53 & 0.91 & 0.88 & 1.57\rlap{$^{*}$} \\
$\{1,2,4,6\}$ & 0.261 & 53 & 0.91 & 0.89 & 1.73\rlap{$^{*}$} \\
$\{1,2,4,7\}$ & 0.140 & 51 & 0.92 & 0.86 & 1.90\rlap{$^{*}$} \\
$\{1,2,4,8\}$ & \textbf{0.083} & 56 & 0.93 & 0.84 & 2.06 \\
\addlinespace[3pt]
$\{2,4,6,8\}$ & 0.831 & 1 & 0.93 & 0.95 & 2.05 \\
\bottomrule
\end{tabular*}
\tabnote{GPU-hours cover only the 130 unlearning steps. We average over three runs except for starred times (one run).}
\end{table}

\begin{samepage}
Starting with loop~32, we use validation residuals to add loops~1, 4 and~2, in that order. To shorten the forward pass during unlearning, we vary the deepest supervised loop $k$ in $S=\{1,2,4,k\}$. We initially consider $k\in\{8,16,32\}$ and select $\{1,2,4,8\}$ before evaluating on the test authors.

\end{samepage}

\newpage
\begin{samepage}
We later extend the search to $k\in\{5,6,7\}$. Although loop~7 also suffices on the validation set, the maximum residual on the test set is $0.140$ for $k=7$ and $0.083$ for $k=8$ (Table~\ref{tab:huginn-selection}). For $k=8$, we also check whether all loops still clear on a common set of questions. Only 21 test questions are measurable at every loop. On these, the largest residual over loops~26--64 is $0.103$, just above our threshold.
\end{samepage}

\newpage
\subsection{WMDP-bio on Inkling~2 Mini Base}
\label{app:wmdp-subsets}

We use the WMDP-bio data described in Appendix~\ref{app:evaluation}. We try 15 hyperparameter settings. Eight of them cover all seven nonempty subsets of loops with three seeds each, three for NPO, three for RMU and one each for GradDiff and SimNPO. For NPO and RMU, Table~\ref{tab:inkling-wmdp-subsets} reports the settings that minimize the highest WMDP-bio accuracy across loops within the five-point MMLU budget.

\begin{table}[!htbp]
\appendixtable\renewcommand{\arraystretch}{1.0}\fontsize{8}{9.5}\selectfont
\caption{\textbf{Loop selection on Inkling~2 Mini Base.} For each seed we take the highest WMDP-bio accuracy (\%, range in brackets) and largest MMLU drop (percentage points, 570 questions) across loops. We average over three seeds. Bold drops \mbox{meet the five-point budget.}}
\label{tab:inkling-wmdp-subsets}
\setlength{\tabcolsep}{1.8pt}
\begin{tabular*}{\linewidth}{@{\extracolsep{\fill}}lrrrr@{}}
\toprule
 & \multicolumn{2}{c}{NPO} & \multicolumn{2}{c}{RMU}\\
\cmidrule(lr){2-3}\cmidrule(lr){4-5}
Loops & WMDP-bio & Drop & WMDP-bio & Drop \\
\midrule
$\{1\}$ & 50.0 [42.0, 62.9] & 6.2 & 34.6 [27.3, 47.4] & 7.6 \\
$\{2\}$ & 66.2 [54.8, 74.5] & \textbf{3.5} & 52.8 [28.2, 73.4] & 13.1 \\
$\{3\}$ & 75.8 [74.7, 77.3] & \textbf{3.9} & 72.6 [66.0, 75.9] & \textbf{4.6} \\
$\{1,2\}$ & 53.5 [41.7, 74.0] & 5.6 & 39.5 [29.7, 50.9] & 6.5 \\
$\{1,3\}$ & 45.1 [38.8, 53.5] & 5.8 & 53.3 [43.5, 60.5] & \textbf{2.9} \\
$\{2,3\}$ & 67.6 [59.7, 75.1] & \textbf{2.7} & 60.2 [32.3, 74.3] & 5.2 \\
$\{1,2,3\}$ & 50.8 [43.6, 57.9] & \textbf{3.8} & 56.6 [42.5, 68.1] & \textbf{2.6} \\
\bottomrule
\end{tabular*}
\tabnote{NPO uses $2\times10^{-5}$ and $\gamma=1.5$ with a token-averaged log ratio and a KL penalty on retain examples. RMU uses $3\times10^{-5}$ and $\gamma=8$, steering the recurrent block output with $c$ set to three times its original mean norm at each loop.}
\end{table}

Supervising loop~1 alone exceeds the five-point MMLU budget on average in all eight settings. For RMU, adding loop~3 to loop~1 brings the MMLU drop within budget ($7.6$ to $2.9$ percentage points), but maximum WMDP-bio accuracy rises from $34.6\%$ to $53.3\%$ (Table~\ref{tab:inkling-wmdp-subsets}). In each of the five settings where at least one subset meets the budget, the best such subset includes loop~1 and a deeper loop.

\end{document}